\documentclass[letterpaper]{article} %
\usepackage[preprint]{aaai2027}  %
\usepackage[hyphens]{url}  %
\usepackage{graphicx} %
\usepackage{natbib}  %
\usepackage{caption} %
\usepackage{algorithm}
\usepackage{algpseudocode}
\usepackage{longtable}

\usepackage{newfloat}
\usepackage{listings}
\DeclareCaptionStyle{ruled}{labelfont=normalfont,labelsep=colon,strut=off} %
\floatstyle{ruled}
\newfloat{listing}{tb}{lst}{}
\floatname{listing}{Listing}

\usepackage{booktabs}

\usepackage{mathtools} %
\usepackage{amsfonts,amssymb,amsthm}
\usepackage[nolist]{acronym}
\usepackage{enumitem} %
\usepackage{makecell}

\newtheorem{theorem}{Theorem}

\begin{acronym}
\acro{DML}[DML]{double machine learning}
\acro{EC}[EC]{eddy covariance}
\acro{GPP}[GPP]{gross primary production}
\acro{LUE}[LUE]{light-use efficiency}
\acro{NEE}[NEE]{net ecosystem exchange}
\acro{NN}[NN]{neural network}
\acro{HNN}[HNN]{hybrid neural network}
\acro{DNN}[NN]{neural network}
\acro{OOD}[OOD]{out-of-distribution}
\acro{RECO}[RECO]{ecosystem respiration}
\acro{SW}[SW]{incoming shortwaves}
\acro{SWC}[SWC]{soil water content}
\acro{doy}[doy]{day of the year}
\acro{VPD}[VPD]{vapor pressure deficit}
\acro{NT}[NT]{nighttime}
\acro{DT}[DT]{daytime}
\acro{SIF}[SIF]{solar-induced chlorophyll fluorescence}
\acro{RMSE}[RMSE]{root-mean-squared error}
\acro{PINN}[PINN]{physics-informed neural network}
\acro{GDHM}[GD-based HM]{gradient-descent-based hybrid modeling}
\acro{DMLHM}[DML-based HM]{DML-based hybrid modeling}
\acro{HM}[HM]{hybrid modeling}
\acro{RF}[RF]{random forest}
\acro{ML}[ML]{machine learning}
\acro{DL}[DL]{deep learning}
\acro{BMS}[BMS]{Bayesian machine scientist}
\acro{HBMS}[HBMS]{hybrid Bayesian machine scientist}
\acro{CMIP}[CMIP]{coupled model intercomparison project}
\acro{KGML}[KGML]{knowledge-guided machine learning}
\acro{XAI}[XAI]{explainable AI}
\acro{PPE}[PPE]{perturbed parameter ensemble}
\acro{ESM}[ESM]{Earth system model}
\acro{OOD}[OOD]{out-of-domain}
\acro{PPM}[PPM]{posterior predictive mean}
\acro{PP}[PP]{posterior predictive}
\acro{MDL}[MDL]{minimum description length}
\acro{HNN}[HNN]{hybrid neural network}
\acro{MCMC}[MCMC]{Markov chain Monte Carlo}
\acro{GP}[GP]{genetic programing}
\acro{EM}[EM]{ensemble mean}
\acro{BIC}[BIC]{Bayesian information criterion}
\acro{NRMSE}[NRMSE]{normalized root-mean-squared error}
\end{acronym}

\newcommand{\smaller}{\footnotesize}

\title{Enhancement of Physical Models with Rashomon-Set-Controlled Deep Learning for Robust Inference and Extrapolation}
\author{
    Kai-Hendrik Cohrs\textsuperscript{\rm 1}\corresponding,
    Gherardo Varando\textsuperscript{\rm 1},
    Christian Reimers\textsuperscript{\rm 2},
    Gustau Camps-Valls\textsuperscript{\rm 1}
}
\affiliations{
    \textsuperscript{\rm 1}Image Processing Laboratory\\
    Universitat de Val{\`e}ncia\\
    Val{\`e}ncia, Spain\\
    \textsuperscript{\rm 2}Department of Biogeochemical Integration\\
    Max-Planck-Institute for Biogeochemistry\\
    Jena, Germany\\
    kai.cohrs@uv.es
}

\begin{document}

\maketitle

\begin{abstract} 
    Physical models offer interpretability and principled extrapolation but are often incomplete. Hybrid models augment a physical component with a flexible data-driven one, yet suffer from equifinality: many distinct decompositions fit the data near-optimally, leading to unstable parameter inference and unreliable extrapolation. We formalize this through the geometry of Rashomon sets over physical parameters and, viewing regularization as a restriction of the auxiliary hypothesis class, prove that the induced Rashomon sets vary upper semi-continuously with the strength of that restriction. This stability justifies seeking the weakest regularization that achieves a prescribed resolution in parameter space, which we realize with a minimal continuation algorithm that requires no tuning against predictive loss. To study equifinality systematically, we introduce a benchmark of 54 semi-parametric problems with scalar physical parameters, spanning additive and multiplicative composition and evaluated across noise levels and sample sizes (486 configurations), with matched extrapolation splits and paired, significance-tested baselines. Across it, hybrid modeling improves physical-parameter recovery and out-of-distribution prediction but not in-distribution accuracy: the operative benefit is robustness and extrapolation, not predictive fit.
\end{abstract}
  
  \section{Introduction}
  Physical models provide interpretable structure and principled extrapolation, but are frequently misspecified or incomplete in practice. Augmenting physical models with flexible learning components has therefore emerged as a promising strategy to combine physical structure with data-driven adaptability \citep{Reichstein2022, SCHWEIDTMANN2024100136}. We focus on \textit{semi-parametric hybrid modeling}~\citep{Thompson19941328,VONSTOSCH201486}, where an  interpretable parametric physical model $f_p$ is augmented by a flexible \ac{ML} model $f_a$.
  
  Purely data-driven models, by contrast, often violate known constraints, lack interpretability and generalize poorly \ac{OOD}~\citep{reichstein19nat,marcus2018deep,Rudin2019Why}. By embedding partial physical knowledge, \ac{HM} aims to overcome these limitations, offering improved \emph{efficiency}, \emph{extrapolation} and \emph{parameter estimation}. Such features are vital in fields such as climate and Earth system modeling, where empirical parameterizations introduce large uncertainties in projections into unseen future climate scenarios~\citep{Eyring2016, Myers2021, Arora2020}.

  Despite its intuitive appeal, empirical evidence for HM's advantages remains limited and often anecdotal: many studies assume benefits without rigorously comparing to purely data-driven models, or emphasize physical consistency and interpretability over parameter estimation \citep{ElGhawi_2023, Feng2022, Tramontana2020, Read2019}. This can be misleading when models are misspecified, where non-identifiability and regularization yield strongly biased estimates \citep{SCHWEIDTMANN2024100136, cohrs_2024}. The central challenge is equifinality \citep{Khatami2019}: many distinct parameter configurations explain the data equally well \citep{WIELAND202160}. This is closely related to the Rashomon effect in machine learning---the existence of multiple near-optimal models with differing structure or predictions \citep{Breiman2001, Semenova_2022, müller2023empiricalevaluationrashomoneffect}---yet there has been little exchange between the hybrid modeling, data assimilation, and machine learning literatures.

\begin{figure*}[t]
      \centering
      \includegraphics[width=0.70\textwidth]{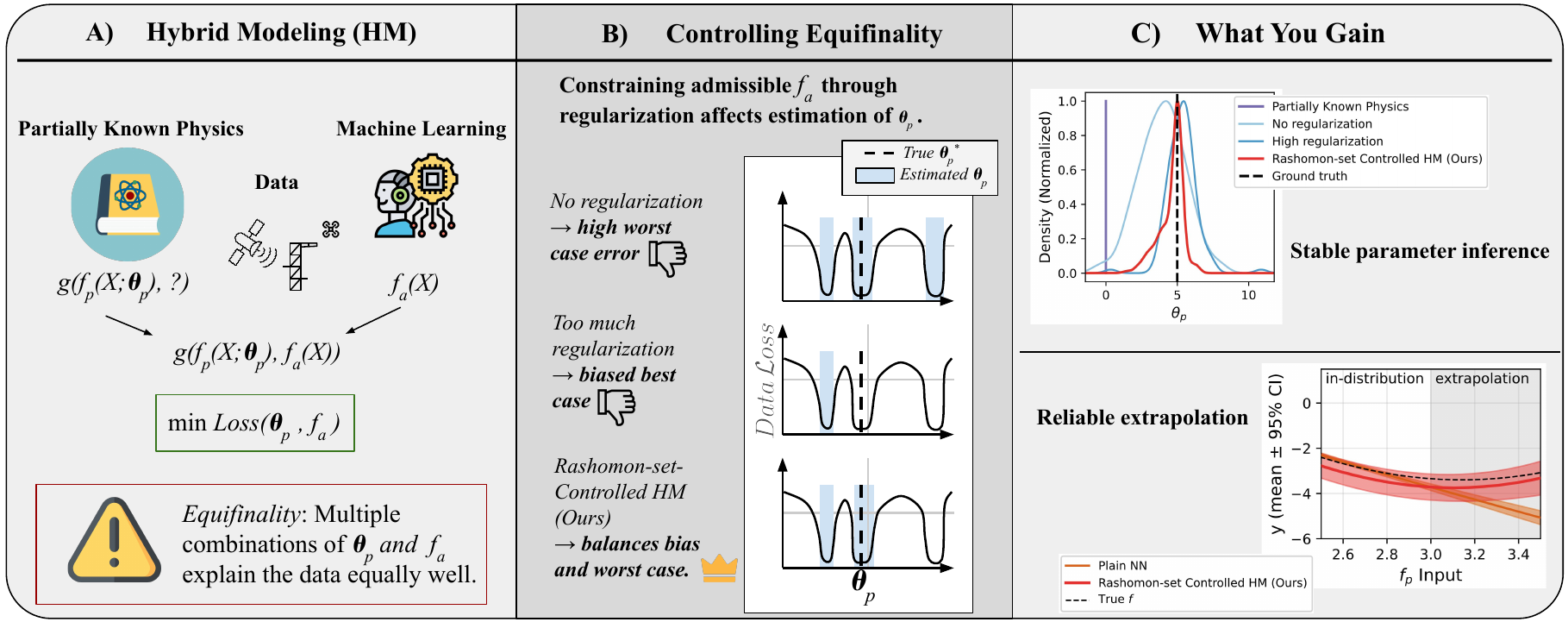}
      \caption{In semi-parametric hybrid models, many decompositions of physics and auxiliary \ac{ML} models explain the data equally well, leading to unstable parameter inference and extrapolation. By constraining the auxiliary model in a controlled way, our approach restricts the set of admissible models, yielding more stable physical parameters and more reliable extrapolation.}
      \label{fig: graphical abstract}
  \end{figure*}

  In this paper, we argue that equifinality in semi-parametric hybrid models can be fruitfully understood through the geometry of Rashomon sets. From this perspective, non-identifiability arises not from optimization failure, but from the existence of large sets of near-optimal solutions that induce ambiguity in the physical parameters. We show that regularization acts as a principled mechanism for constraining the auxiliary hypothesis class, thereby restricting the set of resulting decompositions and enabling controlled inference without requiring full identifiability or overly restrictive modeling assumptions (see also Fig. \ref{fig: graphical abstract}). 
  
  This paper makes the following contributions:

    \begin{enumerate}[nosep]
        \item \textbf{Characterization.} Across the benchmark's 486 configurations, semi-parametric hybrid modeling improves physical-parameter recovery and out-of-distribution prediction, but not in-distribution accuracy. The operative benefit is robustness and extrapolation, not predictive fit, and equifinality governs when it is realized.
        \item \textbf{Formalization.} We cast equifinality in semi-parametric hybrid models as the geometry of Rashomon sets over physical parameters, and prove that these sets vary upper semi-continuously with restrictions on the auxiliary hypothesis class.
    \item \textbf{Benchmark.} We release a benchmark of 54 semi-parametric inference problems with matched extrapolation splits in the physical, auxiliary, and joint directions, and paired baselines with corrected significance testing --- to our knowledge the first instrument for studying hybrid modeling and equifinality in this setting.
    \item \textbf{Algorithm.} We give a minimal continuation algorithm that adjusts regularization to a target \emph{resolution in parameter space} rather than to predictive loss, showing the Rashomon-set view yields a procedure that selects the regularization strength automatically rather than by hand-tuning --- deliberately the simplest mechanism that suffices, meant to demonstrate the formalization is actionable rather than to optimize the search.
    \end{enumerate}

  \section{Hybrid Models and Rashomon Sets}
  \subsection{Semi-parametric Hybrid Modeling}
  We consider the semi-parametric hybrid regression problem defined by:
  \begin{equation}
  Y = g(f_p(X_p), f_a(X_a)) + \varepsilon,
  \end{equation}
  where $f_p(\cdot;\theta_p)$ encodes a partially known physical structure parameterized with relatively few parameters $\theta_p\in\Theta_p\subseteq \mathbb{R}^{d}$ and $f_a$ is a flexible, data-driven auxiliary component. In this work, we focus only on $d=1$. The function $g:\mathbb R \times \mathbb R \to \mathbb R$ specifies how both components interact.
  Important special cases include additive forms $Y = f_p(X_p) + f_a(X_a) + \varepsilon$ and multiplicative forms $Y = f_p(X_p) \cdot f_a(X_a) + \varepsilon$. These yield classes of semi-parametric hybrid models that generalize partially linear and varying coefficient models from statistics and econometrics~\citep{Tsiatis2006, Li2007}. For illustrative purposes, we will focus the discussion here on the additive case. All theoretical results stated in this work apply to both additive and multiplicative composition under the regularity assumptions specified in the proof.
  We focus on the static regression setting. While the framework and our stability result are stated for general parameter dimension $d$, our empirical study concerns the scalar case $d=1$.
  
  A central goal in such models is inference on the physical parameters $\theta_p$. Two key concepts are \emph{identifiability} and \emph{equifinality}~\citep{Khatami2019}. Identifiability refers to the existence of a unique parameter set that can be recovered from observations. Equifinality arises when many parameter sets explain the data equally well, a common issue in environmental modeling~\citep{BEVEN200111}. Importantly, equifinality may arise even when the physical model is theoretically identifiable. Limited data, noise or excessive flexibility in the auxiliary component can induce practical non-identifiability, leading to large uncertainty in $\theta_p$.
  
  If $f_a$ is too expressive, $X_p$ and $X_a$ are correlated or even overlap, $f_a$ may explain variance meant for $f_p$, leading to equifinality. Thus, parameters of $f_p$ are non-identifiable unless additional constraints are imposed. This highlights a central challenge: \emph{naively combining physical and flexible components does not guarantee meaningful inference on $\theta_p$}. Equifinal models may still be used, for instance, when uniqueness is irrelevant, when equifinality is not obvious from the formulation, or when physical laws are only approximate and $f_a$ is expected to correct them. Indeed, equifinal \ac{HM} formulations exist in the literature~\citep{Tramontana2020}, often even with inference as a stated goal. 
  
  \subsection{Equifinality and Rashomon sets}
  To formalize equifinality, we adopt the notion of \emph{Rashomon sets} \citep{Xin2022}. Given a tolerance $\epsilon \ge 0$, the Rashomon set collects all models whose performance is within $\epsilon$ of the optimum. In hybrid modeling, we are interested in the induced Rashomon set over physical parameters.
  We estimate $(\theta_p,f_a)$ by minimizing the population risk
  \begin{align}
  \mathcal{L}(\theta_p,f_a) = \mathbb{E}\left[ \big(Y -g(f_p(X_p;\theta_p),f_a(X_a))\big)^2 \right],
  \label{eq:loss_general}
  \end{align}
  We define the Rashomon set in physical parameter space:
  \begin{align*}
  \mathcal{R}_{\epsilon} = \left\{ \theta_p : \exists f_a \text{ s.t. } \mathcal{L}(\theta_p, f_a) \leq \inf_{\theta'_p, f'_a} \mathcal{L}(\theta'_p, f'_a) + \epsilon \right\}.
  \end{align*}
  This set captures the extent of equifinality: large Rashomon sets indicate substantial uncertainty in $\theta_p$, even among near-optimal models. We summarize its size by the diameter
  \begin{align}
  D_{\epsilon} := \operatorname{diam}(\mathcal{R}_\epsilon)=\sup_{\theta, \theta' \in \mathcal{R}_{\epsilon}} \|\theta - \theta'\|.
  \end{align}

  The Rashomon diameter summarizes the \emph{extent} of the near-optimal set in parameter space. Extent is the defining feature of equifinality: a wide set of near-optimal parameters is precisely what makes inference ambiguous, and the diameter directly answers the operational question of whether $\theta_p$ can be resolved to a target resolution. It does not distinguish \emph{why} the set is wide: a single broad mode, or several disjoint modes can share a diameter. Characterizing this finer structure (modality or connectedness) would refine the picture and is a natural direction for future work, but is not required for the resolution-targeting task we address here.
  
  \subsection{Regularization as a Control Mechanism}
  Regularization, priors or auxiliary objectives are commonly employed in practice to mitigate equifinality \citep{Yin_2021, ElGhawi_2023}. By penalizing the flexibility of $f_a$, regularization constrains the hypothesis class of $f_a$, restricting how strongly the auxiliary component can compensate for changes in $\theta_p$. This connects hybrid modeling to classical results on well-posed inverse problems and to implicit regularization effects in deep learning, where optimization dynamics (e.g., early stopping, dropout, SGD) naturally bias toward simpler functions.
  
  However, regularization introduces a fundamental trade-off: while stronger regularization can reduce equifinality, it may also induce bias and degrade predictive performance. This trade-off becomes apparent in the extreme regimes. Regularization is commonly introduced by augmenting the loss with a penalty on the auxiliary component,
  \begin{align}
  \mathcal{L}_\lambda(\theta_p,f_a) = \mathcal{L}(\theta_p,f_a) + \lambda\,\Omega(f_a),
  \label{eq:reg_loss}
  \end{align}
  where $\Omega(f_a)$ measures the complexity of $f_a$ and $\lambda \ge 0$ controls its strength. We adopt an equivalent viewpoint that is convenient for analysis and algorithm design: penalization can be interpreted as implicitly restricting the admissible auxiliary hypothesis class. Under standard regularity conditions (e.g., convexity and a constraint qualification), constrained and penalized formulations coincide at the level of minimizers (see, e.g., \citet{boyd2004convex}). For an implicit $c$, we therefore write
 $\mathcal{F}_\lambda = \{ f_a : \Omega(f_a) \le c(\lambda) \}$,
  and use $\lambda$ to index a restricted hypothesis class.

  Under this perspective, regularization does not alter the loss used to define near-optimality, but instead controls how strongly the auxiliary component may compensate for changes in $\theta_p$. Rashomon sets are therefore defined with respect to the unregularized loss \eqref{eq:loss_general}, but relative to the restricted hypothesis class $\mathcal{F}_\lambda$.
  We extend the definition of the Rashomon set and its diameter under the restricted hypothesis class with $\mathcal{R}_{\epsilon}(\lambda)$ and $D_{\epsilon}(\lambda)$, respectively. This separation between performance tolerance and hypothesis restriction is central to our approach: $\epsilon$ controls how similar models must be in terms of predictive accuracy, while $\lambda$ governs the admissible decompositions between physical and auxiliary components.

  \textbf{Large $\lambda$ limit: physical identifiability.}
  As $\lambda$ increases, the admissible hypothesis class $\mathcal F_\lambda$ becomes increasingly restricted, limiting the ability of the auxiliary component to compensate for variations in $\theta_p$. In the limit of very strong regularization, $\mathcal F_\lambda$ collapses to a neighborhood of the zero function\footnote{Note that in practice, we still allow $f_a$ to be a constant bias or multiplicative constant in the multiplicative case.} and the hybrid model effectively reduces to the pure physical model $Y \approx f_p(X_p;\theta_p)+0$. Let 
  $\mathcal R_\epsilon^{\text{phys}} = \left\{\theta_p : \mathcal L(\theta_p,0) \le \inf_{\theta'_p} \mathcal L(\theta'_p,0) + \epsilon \right\}$ 
  denote the Rashomon set of the physical model alone and define its diameter 
  $C_\epsilon^{\text{phys}} := \operatorname{diam}(\mathcal R_\epsilon^{\text{phys}}).$
  This quantity can serve as a practical reference scale for parameter resolution and reflects the intrinsic indistinguishability inherent in the physical model under the data and noise conditions.
  
  \textbf{Small-$\lambda$ regime: unrestricted auxiliary models.}
  As $\lambda \to 0$, the constraint on the auxiliary component vanishes and the admissible hypothesis class $\mathcal F_\lambda$ approaches the full function class $\mathcal F$. If $f_a$ is sufficiently expressive, then for any $\theta_p \in \Theta_p$ there exists an auxiliary function $f_a$ such that $\mathcal{L}(\theta_p,f_a) = \inf_{\theta'_p,f'_a} \mathcal{L}(\theta'_p,f'_a).$
  Consequently, for any $\epsilon \ge 0$, the induced Rashomon set satisfies
  $\mathcal R_\epsilon(0) = \Theta_p,$
  corresponding to complete equifinality. Note that in practice, any optimization procedure introduces some form of at least implicit regularization.
  
  \textbf{Balancing equifinality and bias.}
  Our objective is to restrict the hypothesis class just enough to control equifinality, without incurring excessive bias or loss of predictive performance. Given a target resolution $\delta \ge C_\epsilon^{\text{phys}}$, we seek the largest hypothesis class $\mathcal F_\lambda$ corresponding to smallest $\lambda$ such that
  $D_\epsilon(\lambda) \le \delta.$
  Formally, we want to find
  \begin{align}\label{eq:goal}
      \lambda^* = \inf \{ \lambda : D_{\epsilon}(\lambda) \leq \delta \},
  \end{align}
  
  Ideally, one would like to identify the smallest regularization parameter for which the Rashomon set satisfies a prescribed diameter constraint. However, the existence of such a minimum generally requires strong structural assumptions on the loss landscape.
  Sufficient conditions encompass a) global strict convexity of the profiled loss in $\theta_p$, b) local strict convexity around the near-optimal region or c) independent inputs of $f_p$ and $f_a$. Under these conditions, the Rashomon diameter varies continuously (often monotonically) with the regularization strength and the minimum regularization level is attained. 
  
  \section{Stability of Rashomon Sets under Hypothesis Class Restriction}
  In this section, we analyze how restricting the auxiliary hypothesis class affects the induced Rashomon set over physical parameters. Our focus is on stability properties that justify continuation-based inference schemes. We coin the resulting class of models as \emph{Rashomon-set-controlled Hybrid Modeling} (RSC HM).
  
  \subsection{Stability of Rashomon Sets}
  We show that, under mild regularity assumptions, the Rashomon set induced by restricted hypothesis classes varies upper semi-continuously (USC) with the regularization strength. There is a schematic illustration of the property in the appendix (see Fig. \ref{fig: usc}).  In particular, sudden reductions in equifinality can occur, but sudden losses of admissibility cannot.
  
  \begin{theorem}[Stability of admissibility]
  Let $\{\mathcal F_\lambda\}_{\lambda \ge 0}$ be a family of admissible auxiliary hypothesis classes that varies continuously in $\lambda$. Then the induced Rashomon diameter $D_\epsilon(\lambda)$ is upper semi-continuous in $\lambda$.
  \end{theorem}
  \begin{proof}
      See Appendix D, theorem \ref{thm:usc_diameter}.
  \end{proof}
  Upper semi-continuity is sufficient for our purposes: when decreasing the regularization strength, the Rashomon diameter may jump downward, but cannot jump upward, which means that a sudden loss of admissibility under small steps is prevented. In other words, admissibility found at large $\lambda$ persists under refinement, which justifies a safe search from above.
  
  \subsection{Rashomon-set controlled Hybrid Modeling}
  
  \begin{algorithm}[tb]
  \caption{Continuation-based control of equifinality}
  \label{alg:continuation}
  \begin{algorithmic}[1]
  \Require $\epsilon$ (tolerance), $\delta$ (target diameter), $M$ (ensemble size),
           $\gamma > 1$ (coarse growth factor), $k_{\max}$ (max refinement depth),
           $\lambda_0 > 0$, $\lambda_{\max}$ (regularization bounds)
  \Statex \textbf{Phase I — Unconstrained baseline}
  \State Train $M$ models at $\lambda = 0$; compute $D_\epsilon(0)$
  \If{$D_\epsilon(0) \le \delta$}
      \Return $\lambda = 0$, $\;\mathcal{R}_\epsilon(\mathcal{F}_0)$
  \EndIf
  
  \Statex \textbf{Phase II — Coarse search for admissible $\lambda$}
  \State $\lambda \leftarrow \lambda_0$, \quad $\lambda_{\mathrm{adm}} \leftarrow \infty$
  \While{$\lambda \le \lambda_{\max}$}
      \State Train $M$ models at $\lambda$; compute $D_\epsilon(\lambda)$
      \If{$D_\epsilon(\lambda) \le \delta$}
          \State $\lambda_{\mathrm{adm}} \leftarrow \lambda$; \quad \textbf{break}
      \EndIf
      \State $\lambda \leftarrow \gamma\lambda$
  \EndWhile
  \If{$\lambda_{\mathrm{adm}} = \infty$}
      \Return $\lambda_{\min} = \arg\min_\lambda\, D_\epsilon(\lambda)$, $\;\mathcal{R}_\epsilon(\mathcal{F}_{\lambda^*})$
      \quad\Comment{best achievable}
  \EndIf
  
  \Statex \Comment{Phase III - Multi-resolution refinement from above}
  \State $\lambda_{\min} \leftarrow \lambda_{\mathrm{adm}}$, \quad $k \leftarrow 1$
  \While{$k \le k_{\max}$}
      \State $\lambda' \leftarrow \bigl(1 - 2^{-k}\bigr)\,\lambda_{\min}$
      \State Train $M$ models at $\lambda'$; compute $D_\epsilon(\lambda')$
      \If{$D_\epsilon(\lambda') \le \delta$}
          \State $\lambda_{\min} \leftarrow \lambda'$ \Comment{accept: step further left}
      \Else
          \State $k \leftarrow k + 1$ \Comment{reject: halve the step size}
      \EndIf
  \EndWhile
  
  \Return $\lambda_{\min}$, $\;\mathcal{R}_\epsilon(\mathcal{F}_{\lambda_{\min}})$
  \end{algorithmic}
  \end{algorithm}

  Since the minimal admissible regularization level may not be attained, our algorithm \ref{alg:continuation} targets the infimum of admissible regularization parameters. When an admissible regularization exists, the continuation procedure approximates its infimum from above and returns an admissible solution. Otherwise it returns the most identifiable solution found, flagged as infeasible.
  
  \textbf{Algorithmic rationale.} The objective of the proposed procedure is to identify the smallest regularization strength for which equifinality, quantified by the Rashomon diameter $D_\epsilon(\lambda)$, does not exceed a prescribed resolution $\delta$. Formally, we aim to approximate the infimum of eq. \ref{eq:goal}
  which need not be attained in general. Our theoretical analysis establishes that $D_\epsilon(\lambda)$ is upper semicontinuous in $\lambda$, but does not guarantee monotonicity or full continuity. 
  
  The algorithm therefore proceeds in three stages. First, we test whether implicit regularization alone is sufficient to achieve the desired resolution and we train models without any explicit regularization. If the resulting Rashomon diameter is too large, we start a coarse search phase, where the regularization parameter is increased exponentially until an (ideally low) admissible value is found or a predefined maximum $\lambda_{\max}$ is reached. This phase ensures feasibility whenever possible and identifies an initial admissible upper bound on $\lambda^\star$. If no admissible regularization exists, the algorithm returns the iteration with the minimal attained Rashomon diameter.
  
  In the third phase, the algorithm refines the regularization strength from above using a nested sequence of decreasing step sizes. Starting from the first admissible $\lambda$, it proposes reductions of the form $(1 - 2^{-k})\lambda$ for increasing refinement levels $k$. Each proposal is accepted only if admissibility is preserved. This ensures that all intermediate solutions remain admissible while enabling arbitrarily fine approximation of the admissible boundary. The refinement depth, therefore, controls the resolution with which $\lambda^\star$ is approximated, without requiring monotonicity or continuity of $D_\epsilon(\cdot)$.
  
  Overall, the procedure implements a one-sided continuation scheme that leverages upper semicontinuity to balance identifiability and predictive flexibility in a controlled and theoretically justified manner.
  To improve computational efficiency and stabilize training across nearby regularization levels, models at each new regularization value are initialized from solutions obtained at the previous level (warm starts). This continuation strategy mirrors homotopy methods in inverse problems and helps track near-optimal solutions as the admissible hypothesis class is gradually expanded. We provide an example of the algorithm's procedure for a specific problem from the problem set in the appendix in Fig. \ref{fig: Illustrative Example}.
  
  The method prioritizes inferential robustness over computational efficiency. As the aim is to demonstrate that the Rashomon-set view is actionable, we deliberately keep the search simple and use warm starts to reduce redundant training across nearby regularization levels. Training an ensemble at each visited regularization level is substantially more expensive than fitting a single hybrid model, but we do not treat this as a limiting concern: the target problems involve small networks and modest datasets (an ensemble of $M=100$ trains in minutes on a CPU) so the full procedure remains inexpensive in absolute terms and is trivially parallelizable across ensemble members. We regard this as an acceptable one-time inference cost.

  \textbf{Regularization and algorithm parameters.}
  Regularization is applied only to the auxiliary component $f_a$ by penalizing output variability, thereby restricting the admissible auxiliary hypothesis class while evaluating equifinality using the unregularized loss. For each problem, we run the continuation-based procedure initialized at $\lambda=0$, followed by an exponential search over $\lambda$ and a bounded number of refinement steps. Rashomon sets are approximated using ensembles of independently trained hybrid models. We verify that the resulting diameter estimates are stable with respect to ensemble size in Appendix G.
  
  The tolerance $\epsilon$ is not a free parameter: it is set to the empirical noise floor, estimated from the variability of a plain-network reference ensemble. The target resolution $\delta$ is a task-level input specifying how precisely $\theta_p$ must be resolved. As we don't have a downstream task for the synthetic problems, we synthesize a per-problem $\delta$ from the physical model's intrinsic resolution (its curvature-based reference scale $C_\epsilon^{\mathrm{phys}}$). The benchmark conclusions are locally insensitive to this choice (Appendix G). Full details of implementation, parameter choices and estimation procedures are reported in Appendix E.
  
\textbf{Interpretation of termination outcomes.} The continuation procedure may terminate in two different regimes.
  
  (i) \emph{Feasible regime.}
  If there exists $\lambda \ge 0$ such that $D_\epsilon(\lambda) \le \delta$, the algorithm returns an approximation of the smallest regularization strength for which the Rashomon diameter is admissible. In this case, the returned solution achieves the target resolution $\delta$ while maximizing the flexibility of the auxiliary component.
  
  (ii) \emph{Infeasible regime.}
  If no admissible regularization strength exists up to the maximal search value $\lambda_{\max}$, the target resolution $\delta$ is incompatible with the data and noise level. In practice, this result should serve as a diagnostic warning that the data is simply insufficient to identify the physics regardless of regularization. For the evaluation in this paper, the algorithm returns the model corresponding to $\lambda_{\max}$, which minimizes the Rashomon diameter among all considered models and represents the most identifiable solution found under the given hypothesis class.
  Because the ensemble under-covers the true near-optimal set, the estimated diameter is a lower bound on the true diameter. Consequently, infeasibility verdicts are conservative: if no admissible $\lambda$ is found, the target resolution is genuinely unattainable. Feasibility verdicts hold under the ensemble approximation.

  \section{Experiments}
\textbf{Benchmark.} We compiled a diverse benchmark of 54  semi-parametric problems (34 additive, 20 multiplicative) based on established symbolic regression equations \citep{Jin2020, Pagie1997, Vladislavleva2009} over varying dataset size $s \in \{128,512,2048\}$ and noise level $\varepsilon \in \{0.0001, 0.001, 0.01\}$. Each problem requires inferring a physical parameter $\theta_p$ while an auxiliary neural network $f_a$ accounts for unknown structural components. Detailed equations and the exact data-generating process are provided in Appendix A and C.
  The test datasets consist of $1000$ uniformly sampled points from the training domain, all with identical noise. We further evaluate extrapolation by sampling three additional test sets from extrapolation domains, varying either one input or both simultaneously.
  
\textbf{Hybrid modeling problems.} Each equation is formulated as a semi-parametric hybrid model of the form $f_p \oplus f_a$, where $\oplus$ denotes additive, multiplicative, or ratio-based composition. The physical component $f_p$ depends on a single input and contains one scalar parameter $\theta_p$ to be inferred.
  The auxiliary component $f_a$ is implemented as a neural network and depends on both inputs (equifinal formulation). While some problems remain identifiable even in the equifinal formulation, this setting generally induces strong practical non-identifiability by allowing $f_a$ to compensate for variations in $\theta_p$.
  The resulting problem configurations are summarized in the appendix Table \ref{tbl:hybrid_modeling_problems_add} and Table \ref{tbl:hybrid_modeling_problems_mult}.
  
\textbf{$Q_{10}$ model of ecosystem respiration.} We further evaluate our approach on a real-world inference problem from environmental sciences. The $Q_{10}$ respiration model describes the dependence of ecosystem respiration on air temperature $T_A$ with 
  $R_{\mathrm{eco}}(X,T_A)
  =
  R_b(X)\cdot Q^{(T_A-15)/10}$,
  where $Q$ denotes temperature sensitivity and $R_b(X)$ the base respiration rate driven by meteorological variables $X$.
  The parameter $Q_{10}$ cannot be directly measured and is often fixed to heuristic values between $1.5$ and $2$, despite strong empirical variability. In the literature, it has been reported as $1.4\pm0.1$ \citep{mahecha2010}. This makes the problem well-suited for evaluating robust inference under equifinality.
\textbf{Hybrid neural networks.} Hybrid models jointly optimize $\theta_p$ and the weights of a two-layer ReLU network ($64$ hidden units, batch normalization) using Adam~\citep{kingma2017}; the small number of interpretable parameters coupled to a high-dimensional auxiliary component makes inference particularly sensitive to equifinality. Further optimization details are in Appendix E.  

\textbf{Model ensembles and Rashomon sets.} For each regularization level, we train an ensemble of $M=100$ models with $\theta_p$ initialized uniformly in $[-10,10]$; the small networks train in parallel on a single node in JAX~\citep{bradburyJAX2018}.
  
\textbf{Baselines.} Most other \textit{identifiability-aware} estimators are tailored to a specific structural class, such as partially linear~\citep{Robinson1988} or varying-coefficient models~\citep{Hastie1993}, and they cannot be instantiated in the general equifinal setting: they rely on a separability or conditional-variation condition between the physical covariate and the auxiliary argument, which is precisely what equifinality removes when the auxiliary component shares inputs with the physical model. Furthermore, they are not generally applicable over our full problem set. The generally applicable comparisons are therefore the hybrid model itself under unregularized or fixed regularization, together with pure-physics and plain-network references, which we use as our baselines.

  \begin{itemize}[nosep]
    \item \textbf{Partial physics}: the physical model augmented with a scalar bias or
    coefficient, optimized using BFGS.
    \item \textbf{Unregularized hybrid}: hybrid model trained with $\lambda=0$.
    \item \textbf{Fixed-regularization hybrid}: hybrid models trained with constant
    regularization strength $\lambda \in \{0.01,0.1,1,10,100, 1000\}$.
    \item \textbf{Plain neural network}: a neural network of identical architecture
    trained on all inputs.
\end{itemize}
All baselines are trained using the same ensemble size and optimization protocol to ensure comparability.

\textbf{Evaluation metrics.}
We evaluate inference quality and predictive performance. \emph{Inference metrics} over the set of estimated $\theta_p$: (i) distance from the true parameter to a representative (best training model), (ii) minimum and (iii) maximum distance to the true parameter---characterizing closeness, best case, and worst-case robustness. \emph{Predictive performance} uses normalized RMSE (NRMSE); for $Q_{10}$ we report RMSE in physical units, and for periodic parameters errors are computed modulo $2\pi$.
  
  \textbf{Reproducibility.}
  The code and benchmark generation scripts used for all
  experiments are available at
  \url{https://github.com/KaiHCohrs/rashomon-set-controlled-hybrid-modeling}. Exact parameter choices and implementation details are provided in Appendix E.
  
  \section{Results}
  Beyond comparing methods, these experiments characterize when hybrid modeling helps: across all 486 configurations, the advantage of embedding physics appears in parameter estimation error and out-of-distribution prediction, not in in-distribution accuracy.
  We evaluate whether restricting the auxiliary hypothesis class improves (i) robustness of physical parameter inference and (ii) extrapolation beyond the training distribution. 
  Across problems, the proposed method consistently reduces worst-case parameter error and improves extrapolation, while preserving best-achievable accuracy and predictive performance in-distribution.
  
  \subsection{Improved Robust Inference}

  \begin{figure}[t]
      \centering
      \includegraphics[width=0.40\textwidth]{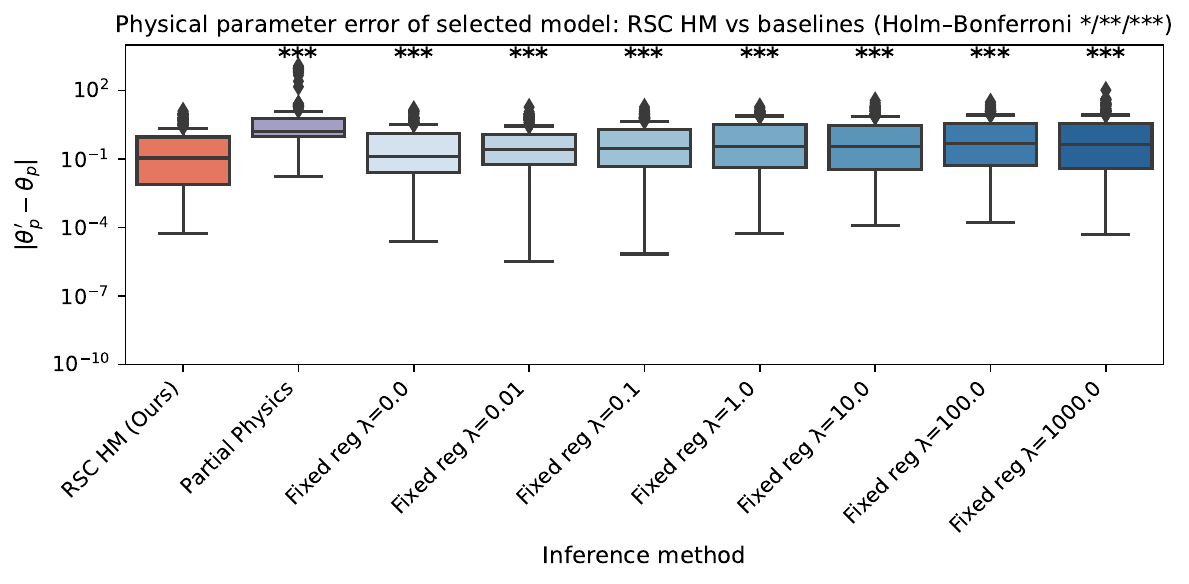}
      \caption{Boxplots show the absolute error of the physical parameters for the model selected by training-set performance. The proposed Rashomon-set–controlled approach achieves significantly lower error compared to baselines (Holm–Bonferroni corrected pairwise tests; *** p < 0.001).}
      \label{fig: inference boxplot joint}
  \end{figure}
  
  \begin{figure}[t]
      \centering
      \includegraphics[width=0.35\textwidth]{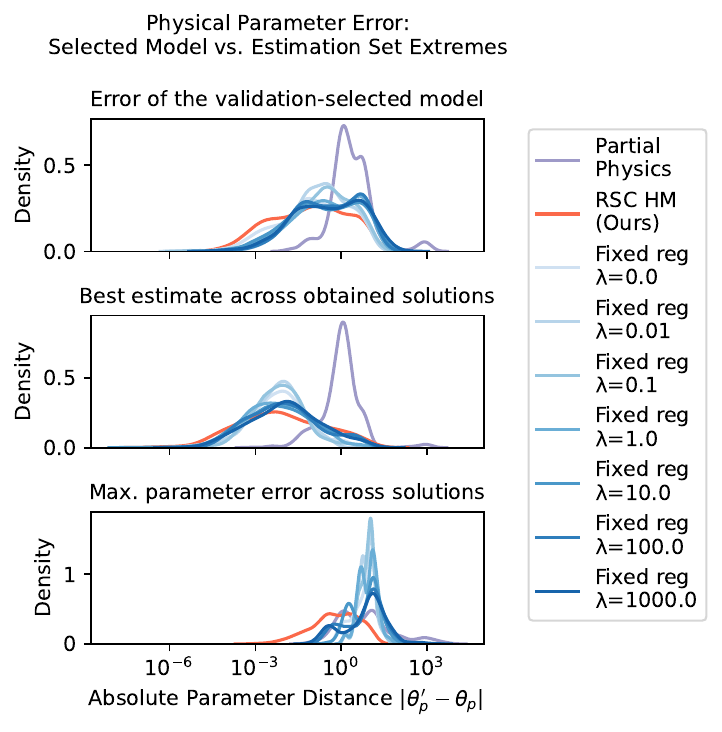}
      \caption{Parameter inference accuracy and stability across methods. For each inference method, we report the physical-parameter error of (i) the selected model (chosen by training performance), (ii) the best estimate and (iii) the worst estimate among all solutions obtained by the training procedure. RSC HM preserves achievable accuracy while substantially reducing worst-case error, indicating more stable and less ambiguous parameter inference.}
      \label{fig: inference grid joint}
  \end{figure}
  
Fig. \ref{fig: inference boxplot joint} shows the error of the deployed model selected by training-set performance across all problems. All hybrid models clearly beat partial physics, showing their general advantage for parameter estimation. The continuation-based approach achieves significantly lower parameter error than all baselines. This demonstrates that controlling equifinality improves the practical recoverability of physical parameters without requiring identifiability of the full hybrid model.

To separate achievable accuracy from equifinality-induced uncertainty, Figure~3 reports the selected-model error alongside the best and worst estimate across all solutions obtained during training. Two patterns emerge: the best achievable estimate is preserved (minimum error comparable to or better than competing methods), while the worst-case error is substantially reduced. This contraction of the admissible parameter range indicates that restricting the auxiliary component reduces ambiguity in the physics/ML decomposition. 

These effects are consistent across additive and multiplicative hybrid formulations. Detailed results by operator type are reported in Appendix F. In multiplicative settings, improvements primarily manifest as reduced worst-case error rather than improved best-case accuracy, reflecting that equifinality is dominated by scaling ambiguities that do not strongly affect predictive performance.
Overall, the results support the paper's central premise: equifinality arises from overly flexible auxiliary components and controlling their hypothesis class yields more stable and interpretable physical parameter inference.
  Beyond interpretability, a central promise of hybrid modeling is more robust extrapolation to unseen regimes, which we evaluate next.
  \begin{figure}[t]
      \centering
      \includegraphics[width=0.33\textwidth]{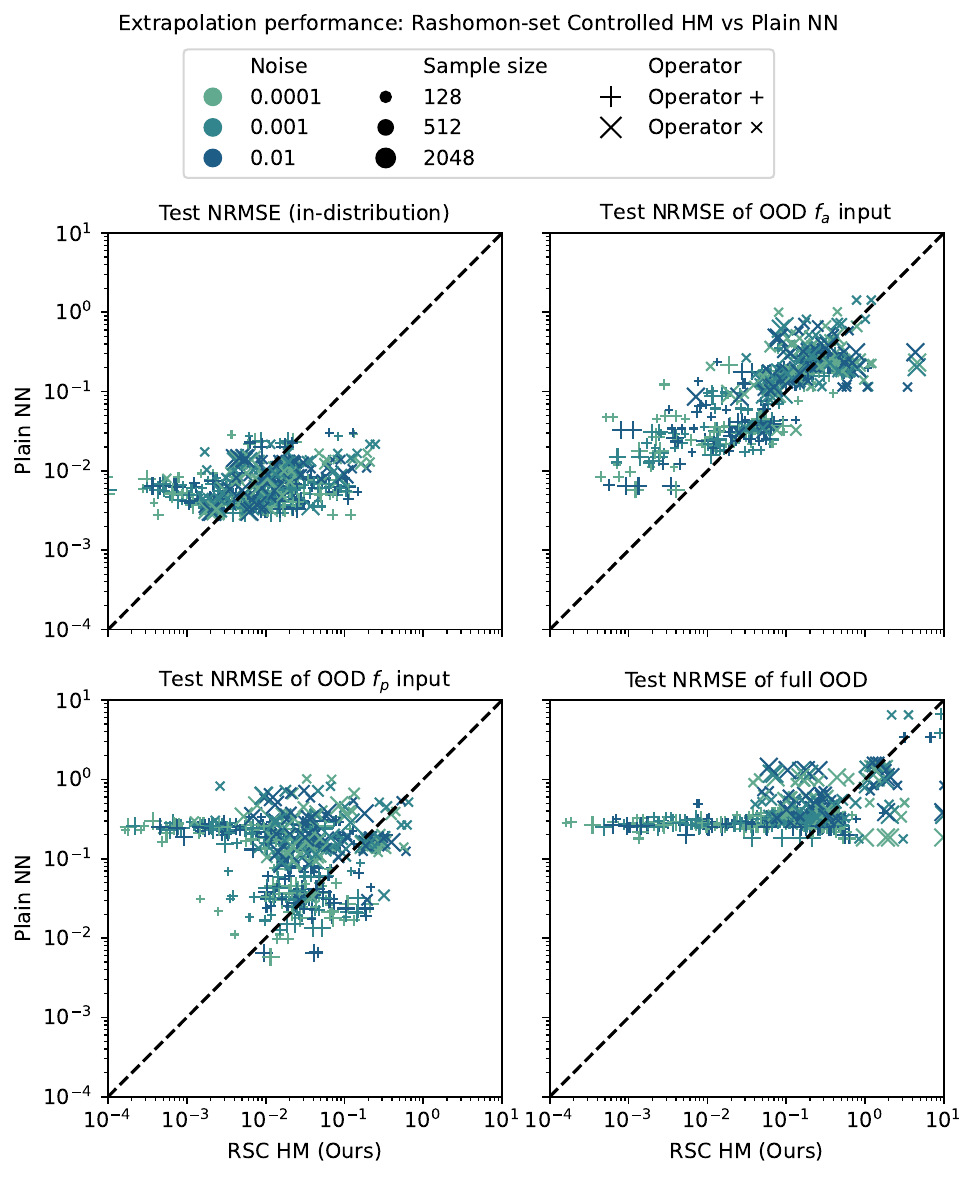}
      \caption{Model performance over different test scenarios comparing a plain NN and the Rashomon-set Controlled HM. For all problems, we selected models based on training-set performance. While the plain NN has a slight edge in distribution, in the extrapolation tasks, the hybrid modeling approach clearly shows an overall advantage.}
      \label{fig: extrapolation joint}
  \end{figure}

\textbf{Termination Analysis.} The continuation terminated at $\lambda=0$ in 78 cases, found an admissible set in 214, and returned the smallest achievable diameter (infeasible) in 194 --- confirming the method adapts to problem-specific identifiability rather than regularizing uniformly (Appendix F).
  
  \subsection{Improved Extrapolation}

Figure~\ref{fig: extrapolation joint} compares extrapolation between plain neural networks and RSC hybrid models. Purely data-driven models match or slightly outperform hybrid models within the training distribution, but degrade substantially under extrapolation, whereas hybrid models maintain stable predictive accuracy beyond the training range. This reflects the complementary roles of the two components: the physical model supplies structure that remains valid outside the observed domain, while restricting the auxiliary hypothesis class prevents it from compensating for incorrect physical parameters in a way that would harm extrapolation.

In-distribution, purely data-driven models occasionally achieve lower error when data are abundant (App. F, Fig. \ref{fig: heatmap performance}), but this does not translate into better extrapolation, which remains consistently better for the constrained hybrid. Hybrid modeling is thus not primarily advantageous for interpolation accuracy, but for preserving physically meaningful structure that supports generalization beyond the training domain.

  \begin{figure}[t]
\center
  \includegraphics[width=0.60\linewidth]{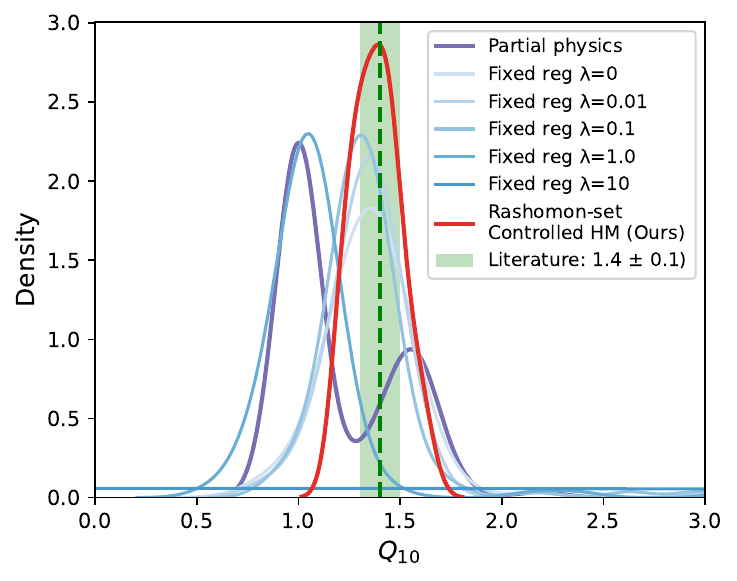}
  \caption{\textbf{Parameter stability under equifinality control.}
  Distribution of inferred $Q_{10}$ values across runs.
  The proposed method concentrates estimates near the literature value
  while substantially reducing dispersion compared to fixed
  regularization and partial physics. The dotted red line indicates
  the deployed model (best train performance).}
  \label{fig:q10_compact}
  \end{figure}

  \begin{table}
    \setlength{\tabcolsep}{4pt}
  \caption{Predictive performance and robustness under temporal shift (year of training: 2004). Performance is reported for the selected model and the range across all runs. Lower NRMSE is better. FR stands for fixed regularization.}
  \label{tab:q10_compact}
  \begin{tabular}{lcc}
  \toprule
  Method & Test in 2004 & Test in 2005 \\
  \midrule
  \makecell[l]{Partial physics} & 0.088 {\smaller [0.088, 0.100]} & 0.088 {\smaller [0.088, 0.103]} \\
  \midrule
  Plain NN & 0.082 {\smaller [0.079, 0.094]} & 0.091 {\smaller [0.082, 0.098]} \\
  \midrule
  \makecell[l]{FR \smaller($\lambda=0$)} & 0.080 {\smaller [0.079, 0.094]} & 0.089 {\smaller [0.082, 0.094]} \\
  \midrule
  \makecell[l]{FR \smaller($\lambda=0.01$)} & 0.080 {\smaller [0.079, 0.097]} & 0.085 {\smaller [0.082, 0.098]} \\
  \makecell[l]{FR \smaller($\lambda=0.1$)} & 0.080 {\smaller [0.079, 0.092]} & 0.083 {\smaller [0.082, 0.096]} \\
  \makecell[l]{FR \smaller($\lambda=1$)} & 0.081 {\smaller [0.079, 0.095]} & 0.084 {\smaller [0.082, 0.104]} \\
  \makecell[l]{FR \smaller($\lambda=10$)} & 0.125 {\smaller [0.125, 0.131]} & 0.132 {\smaller [0.132, 0.142]} \\
  \midrule
  RSC-HM & 0.079 {\smaller [0.079, 0.081]} & 0.085 {\smaller [0.083, 0.087]} \\
  \bottomrule
  \end{tabular}
  \end{table}

  \subsection{$Q_{10}$ Model of Ecosystem Respiration}
We evaluate the method on respiration data, estimating $Q_{10}$ under temporal shift (train NT-2004, test NT-2005). On this dataset the target resolution is already met at $\lambda = 0$: the continuation stabilizes the estimate without engaging regularization, an instance of the method's adaptive behavior rather than a failure to activate. Compared to baselines, it concentrates estimates near the literature value ($Q_{10} = 1.4 \pm 0.1$) while substantially reducing worst-case predictive error across runs under temporal shift (Fig. \ref{fig:q10_compact}, Table \ref{tab:q10_compact}). The benchmark's admissible and infeasible regimes exercise the remaining phases that $Q_{10}$ does not.
  
  \section{Conclusion}
  We revisited semi-parametric hybrid modeling through the lens of equifinality, showing that ambiguity in physical parameters arises from large sets of near-optimal decompositions and that restricting the auxiliary hypothesis class provides a principled mechanism to control it, enabling inference at a prescribed resolution without requiring full identifiability. Empirically, this reduces worst-case parameter ambiguity while preserving predictive performance, and hybrid models retain their key advantage over purely data-driven approaches: improved generalization beyond the training distribution when partial physical knowledge is available.

  Our empirical study covers scalar physical parameters, which isolates equifinality between physical and auxiliary components without confounding it with interactions among multiple parameters. The stability result (Theorem 1) holds for general dimension $d$. Dynamic hybrid models raise identifiability questions specific to their temporal structure and are a distinct problem we leave to future work.

  These results clarify the role of hybrid modeling in scientific inference: hybrid models are most beneficial when reliable parameter estimation or extrapolation is required, and there, controlling equifinality is what translates predictive accuracy into meaningful scientific insight.

  \section{Acknowledgments}
  This project has received funding from the European Research Council (ERC) under the European Union's Horizon 2020 research and innovation programme (grant agreement No 855187, USMILE). It has also received funding from the European Union's Horizon Europe research and innovation programme under grant agreements No 101130544 (ThinkingEarth) and No 101137682 (AI4PEX). Funded by the European Union.
  \bibliography{local-refs}
  \newpage
\clearpage
\onecolumn

\appendix
\onecolumn
\begin{center}
    \Large\bfseries
    Enhancement of Physical Models with Rashomon-Set-Controlled Deep Learning\\
    for Robust Inference and Extrapolation\\
    (Supplementary Material)
\end{center}
\section{Appendix A: Equations and hybrid modeling problems} 
  
  \begin{table*}[h!]
  \centering
  \begin{tabular}{|c|c|c|c|c|c|}
  \hline
  N\textsuperscript{\underline{o}} & Name & Equation & Parameter Values & Training  & Extrapolation \\
  & & & & Domain &  Domain\\
  \hline
  1 & Jin-1 & $a_0 \cdot  x_0 ^ 4 + a_1 \cdot  x_0 ^ 3 + a_2 \cdot  x_1 ^ 2 + a_3 \cdot  x_1$ & $a_0 = 2.5,a_1 = -1.3,$ & $[-3, 3]\times$ & $[3, 3.5]\times$ \\
  & & & $a_2 = 0.5,a_3 = -1.7$ & $[-3, 3]$& $[3, 3.5]$\\
  \hline
  2 & Jin-3 & $a_0 \cdot  x_0 ^ 3 + a_1 \cdot  x_1 ^ 3 + a_2 \cdot  x_1 + a_3 \cdot  x_0$ & $a_0 = 0.2,a_1 = 0.5,$ & $[-3, 3]\times$ & $[3, 3.5]\times$ \\
  & & & $a_2 = -1.2,a_3 = -0.5$ & $[-3, 3]$& $[3, 3.5]$\\
  \hline
  3 & Jin-4 & $a_0 \cdot  \exp(a_1 \cdot  x_0 + a_2)$ & $a_0 = 1.5,a_1 = 1,$ & $[-3, 3]\times$ & $[3, 3.5]\times$ \\
  & &  $+ a_3 \cdot  \cos( a_4 \cdot  x_1 + a_5)$ & $a_2 = 0,a_3 = 5,$ & $[-3, 3]$& $[3, 3.5]$\\
  & & & $a_4 = 1,a_5 = 0$ & & \\
  \hline
  4 & Pagie-1 & $a_0 / (a_1 + x_0 ^ {-4}) + a_2 / (a_3 + x_1 ^ {-4})$ & $a_0 = 1,a_1 = 1,$ & $[-5, 5]\times$ & $[5, 6]\times$ \\
  & & & $a_2 = 1,a_3 = 1$ & $[-5, 5]$& $[5, 6]$\\
  \hline
  5 & New-1 & $a_0 \cdot  x_0 ^ 4 + a_1 \cdot  x_0 ^ 3 + a_2 \cdot  \cos( a_3 \cdot  x_1 + a_4)$ & $a_0 = 2.5,a_1 = -1.3,$ & $[-3, 3]\times$ & $[3, 4]\times$ \\
  & & & $a_2 = 5,a_3 = 1$ & $[-3, 3]$& $[3, 4]$\\
  \hline
  6 & New-2 & $a_0 \cdot  \exp(a_1 \cdot  x_0 + a_2) + a_3 \cdot  x_1 ^ 2 + a_4 \cdot  x_1$ & $a_0 = 1.5,a_1 = 1,$ & $[-3, 3]\times$ & $[3, 4]\times$ \\
  & & & $a_2 = 0,a_3 = 0.5$ & $[-3, 3]$ & $[3, 4]$\\
  \hline
  7 & New-3 & $a_0 \cdot  \exp(a_1 \cdot  x_0 + a_2) + a_3 / (a_4 + x_1 ^ {-4})$ & $a_0 = 1.5,a_1 = 1,$ & $[-3, 3]\times$ & $[3, 4]\times$ \\
  & & & $a_2 = 0,a_3 = 1$ & $[-5, 5]$ & $[5, 7]$\\
  \hline
  8 & New-4 & $a_0 \cdot  x_0 ^ 4 + a_1 \cdot  x_0 ^ 3 + a_2 / (a_3 + x_1 ^ {-4})$ & $a_0 = 2.5,a_1 = -1.3,$ & $[-3, 3]\times$ & $[3, 4]\times$ \\
  & & & $a_2 = 1,a_3 = 1$ & $[-5, 5]$ & $[5, 7]$\\
  \hline
  9 & Jin-5 & $a_0 \cdot  \sin(a_1 \cdot  x_0 + a_2) \cdot  \cos( a_3 \cdot  x_1 + a_4)$ & $a_0 = 6,a_1 = 1,$ & $[-3, 3]\times$ & $[3, 3.5]\times$ \\
  & & & $a_2 = 0,a_3 = 1$ & $[-3, 3]$ & $[3, 3.5]$\\
  \hline
  10 & Vlad.-1 & $\exp(a_0 \cdot  (x_0 + a_1) ^ 2) / (a_2 + (x_1 + a_3) ^ 2)$ & $a_0 = -1,a_1 = -1,$ & $[0.3, 4]\times$ & $[4, 4.5]\times$ \\
  & & & $a_2 = 1.2,a_3 = -2.5$ & $[0.3, 4]$ & $[4, 4.5]$\\
  \hline
  11 & Vlad.-8 & $((x_0 + a_0) ^ 4 + (x_1 + a_1) ^ 3$ & $a_0 = -3,a_1 = -3,$ & $[0.05, 6.05]\times$ & $[6.05, 6.5]\times$ \\
  & & $ + a_2 \cdot  (x_1 + a_3)) / ((x_1 + a_4) ^ 4 + a_5)$ & $a_2 = -1,a_3 = -3,$ & $[0.05, 6.05]$ & $[6.05, 6.5]$ \\
  & & & $a_4 = -2,a_5 = 10$ & & \\
  \hline
  12 & New-5 & $a_0 \cdot  \sin(a_1 \cdot  x_0 + a_2) \cdot  (a_3 \cdot  x_1 ^ 2 + a_4 \cdot  x_1)$ & $a_0 = 6,a_1 = 1,$ & $[-3, 3]\times$ & $[3, 4]\times$ \\
  & & & $a_2 = 0,a_3 = 0.5$ & $[-3, 3]$ & $[3, 4]$ \\
  \hline
  13 & New-6 & $a_0 \cdot  \exp(a_1 \cdot  x_0 + a_2) \cdot  (a_3 \cdot  x_1 ^ 2 + a_4 \cdot  x_1)$ & $a_0 = 1.5,a_1 = 1,$ & $[-3, 3]\times$ & $[3, 4]\times$ \\
  & & & $a_2 = 0,a_3 = 0.5$ & $[-3, 3]$ & $[3, 4]$\\
  \hline
  \end{tabular}
  \caption{Equations used to generate the datasets for the hybrid modeling problems. Adapted from \citet{Jin2020}, \citet{Pagie1997} and \citet{Vladislavleva2009}. Note that some parameters from the equations do not appear in the hybrid modeling inference problems.}
  \label{tbl:equations}
  \end{table*}

  \begin{table*}[h!]
\centering
\begin{tabular}{|c|c|c|c|}
\hline
Number & Problem Name & $f_p$ & Type ($g$) \\
\hline
1 & Jin-1-1 & $a_0 \cdot  x_0 ^ 4 -1.3 \cdot  x_0 ^ 3$ & $f_p + f_a$ \\
\hline
2 & Jin-1-2 & $2.5 \cdot  x_0 ^ 4 + a_1 \cdot  x_0 ^ 3$ & $f_p + f_a$ \\
\hline
3 & Jin-1-3 & $a_2 \cdot  x_1 ^ 2 -1.7 \cdot  x_1$ & $f_p + f_a$ \\
\hline
4 & Jin-1-4 & $0.5 \cdot  x_1 ^ 2 + a_3 \cdot  x_1$ & $f_p + f_a$ \\
\hline
5 & Jin-3-1 & $a_0 \cdot  x_0 ^ 3 -0.5 \cdot  x_0$ & $f_p + f_a$ \\
\hline
6 & Jin-3-2 & $0.2 \cdot  x_0 ^ 3 + a_3 \cdot  x_0$ & $f_p + f_a$ \\
\hline
7 & Jin-3-3 & $a_1 \cdot  x_1 ^ 3 -1.2 \cdot  x_1$ & $f_p + f_a$ \\
\hline
8 & Jin-3-4 & $0.5 \cdot  x_1 ^ 3 + a_2 \cdot  x_1$ & $f_p + f_a$ \\
\hline
9 & Jin-4-1 & $a_0 \cdot  \exp(1 \cdot  x_0 + 0)$ & $f_p + f_a$ \\
\hline
10 & Jin-4-2 & $1.5 \cdot  \exp(a_1 \cdot  x_0 + 0)$ & $f_p + f_a$ \\
\hline
11 & Jin-4-3 & $1.5 \cdot  \exp(1 \cdot  x_0 + a_2)$ & $f_p + f_a$ \\
\hline
12 & Jin-4-4 & $a_3 \cdot  \cos( 1 \cdot  x_1 + 0)$ & $f_p + f_a$ \\
\hline
13 & Jin-4-5 & $5 \cdot  \cos( a_4 \cdot  x_1 + 0)$ & $f_p + f_a$ \\
\hline
14 & Jin-4-6 & $5 \cdot  \cos( 1 \cdot  x_1 + a_5)$ & $f_p + f_a$ \\
\hline
15 & Pagie-1-1 & $a_0 / (1 + x_0 ^{-4})$ & $f_p + f_a$ \\
\hline
16 & Pagie-1-2 & $1 / (a_1 + x_0 ^{-4})$ & $f_p + f_a$ \\
\hline
17 & New-1-1 & $a_0 \cdot  x_0 ^ 4 -1.3 \cdot  x_0 ^ 3$ & $f_p + f_a$ \\
\hline
18 & New-1-2 & $2.5 \cdot  x_0 ^ 4 + a_1 \cdot  x_0 ^ 3$ & $f_p + f_a$ \\
\hline
19 & New-1-3 & $5 \cdot  \cos( a_3 \cdot  x_1 + 0)$ & $f_p + f_a$ \\
\hline
20 & New-1-4 & $5 \cdot  \cos( 1 \cdot  x_1 + a_4)$ & $f_p + f_a$ \\
\hline
21 & New-2-1 & $a_0 \cdot  \exp(1 \cdot  x_0 + 0)$ & $f_p + f_a$ \\
\hline
22 & New-2-2 & $1.5 \cdot  \exp(a_1 \cdot  x_0 + 0)$ & $f_p + f_a$ \\
\hline
23 & New-2-3 & $1.5 \cdot  \exp(1 \cdot  x_0 + a_2)$ & $f_p + f_a$ \\
\hline
24 & New-2-4 & $a_3 \cdot  x_1 ^ 2 -1.7 \cdot  x_1$ & $f_p + f_a$ \\
\hline
25 & New-2-5 & $0.5 \cdot  x_1 ^ 2 + a_4 \cdot  x_1$ & $f_p + f_a$ \\
\hline
26 & New-3-1 & $a_0 \cdot  \exp(1 \cdot  x_0 + 0)$ & $f_p + f_a$ \\
\hline
27 & New-3-2 & $1.5 \cdot  \exp(a_1 \cdot  x_0 + 0)$ & $f_p + f_a$ \\
\hline
28 & New-3-3 & $1.5 \cdot  \exp(1 \cdot  x_0 + a_2)$ & $f_p + f_a$ \\
\hline
29 & New-3-4 & $a_3 / (1 + x_1 ^{-4})$ & $f_p + f_a$ \\
\hline
30 & New-3-5 & $1 / (a_4 + x_1 ^{-4})$ & $f_p + f_a$ \\
\hline
31 & New-4-1 & $a_0 \cdot  x_0 ^ 4 -1.3 \cdot  x_0$ & $f_p + f_a$ \\
\hline
32 & New-4-2 & $2.5 \cdot  x_0 ^ 4 + a_1 \cdot  x_0$ & $f_p + f_a$ \\
\hline
33 & New-4-3 & $a_2 / (1 + x_1 ^{-4})$ & $f_p + f_a$ \\
\hline
34 & New-4-4 & $1 / (a_3 + x_1 ^{-4})$ & $f_p + f_a$ \\
\hline
\end{tabular}
\caption{Table of additive hybrid modeling problems generated for this study. The first part of the problem name links to the underlying equations from which the data is generated. The type describes the formal hybrid model the problem is supposed to be solved with, where $f_p$ represents the known physics including an unknown parameter we aim to infer jointly.}
\label{tbl:hybrid_modeling_problems_add}
\end{table*}

  \begin{table*}[h!]
\centering
\begin{tabular}{|c|c|c|c|}
\hline
Number & Problem Name & $f_p$ & Type ($g$) \\
\hline
1 & Jin-5-1 & $\sin(a_1 \cdot  x_0 + 0)$ & $f_p \cdot  f_a$ \\
\hline
2 & Jin-5-2 & $\sin(1 \cdot  x_0 + a_2)$ & $f_p \cdot  f_a$ \\
\hline
3 & Jin-5-3 & $\cos( a_3 \cdot  x_1 + 0)$ & $f_p \cdot  f_a$ \\
\hline
4 & Jin-5-4 & $\cos( 1 \cdot  x_1 + a_4)$ & $f_p \cdot  f_a$ \\
\hline
5 & Vlad.-1-1 & $\exp(a_0 \cdot  (x_0 -1) ^ 2)$ & $f_p / f_a$ \\
\hline
6 & Vlad.-1-2 & $\exp(-1 \cdot  (x_0 + a_1) ^ 2)$ & $f_p / f_a$ \\
\hline
7 & Vlad.-1-3 & $(a_2 + (x_1 -2.5) ^ 2)$ & $f_a / f_p$ \\
\hline
8 & Vlad.-1-4 & $(1.2 + (x_1 + a_3) ^ 2)$ & $f_a / f_p$ \\
\hline
9 & Vlad.-8-1 & $((x_0 + a_0) ^ 4 + (x_1 -3) ^ 3 -1 \cdot  (x_1 -3))$ & $f_p / f_a$ \\
\hline
10 & Vlad.-8-2 & $((x_0 -3) ^ 4 + (x_1 + a_1) ^ 3 -1 \cdot  (x_1 -3))$ & $f_p / f_a$ \\
\hline
11 & Vlad.-8-3 & $((x_0 -3) ^ 4 + (x_1 -3) ^ 3 + a_2 \cdot  (x_1 -3))$ & $f_p / f_a$ \\
\hline
12 & Vlad.-8-4 & $((x_0 -3) ^ 4 + (x_1 -3) ^ 3 -1 \cdot  (x_1 + a_3))$ & $f_p / f_a$ \\
\hline
13 & New-5-1 & $6 \cdot  \sin(a_1 \cdot  x_0 + 0)$ & $f_a \cdot  f_p$ \\
\hline
14 & New-5-2 & $6 \cdot  \sin(1 \cdot  x_0 + a_2)$ & $f_a \cdot  f_p$ \\
\hline
15 & New-5-3 & $(a_3 \cdot  x_1 ^ 2 -1.7 \cdot  x_1)$ & $f_a \cdot  f_p$ \\
\hline
16 & New-5-4 & $(0.5 \cdot  x_1 ^ 2 + a_4 \cdot  x_1)$ & $f_a \cdot  f_p$ \\
\hline
17 & New-6-1 & $1.5 \cdot  \exp(a_1 \cdot  x_0 + 0)$ & $f_a \cdot  f_p$ \\
\hline
18 & New-6-2 & $1.5 \cdot  \exp(1 \cdot  x_0 + a_2)$ & $f_a \cdot  f_p$ \\
\hline
19 & New-6-3 & $(a_3 \cdot  x_1 ^ 2 -1.7 \cdot  x_1)$ & $f_a \cdot  f_p$ \\
\hline
20 & New-6-4 & $(0.5 \cdot  x_1 ^ 2 + a_4 \cdot  x_1)$ & $f_a \cdot  f_p$ \\
\hline
\end{tabular}
\caption{Table of multiplicative hybrid modeling problems generated for this study. The first part of the problem name links to the underlying equations from which the data is generated. The type describes the formal hybrid model the problem is supposed to be solved with, where $f_p$ represents the known physics including an unknown parameter we aim to infer jointly.}
\label{tbl:hybrid_modeling_problems_mult}
\end{table*}

  \twocolumn
\section{Appendix B: Expanded related work}
  \label{sec:related_works}
  The stabilization of parameters through hypothesis restriction is conceptually related to Bayesian posterior concentration, where the posterior mass increasingly clusters around the true parameter value as the prior or data constraints tighten~\citep{ghosal2017fundamentals}. Our continuation-based Rashomon control is complementary in that it constrains the auxiliary hypothesis class to obtain a target resolution on parameters.
  \ac{HM} is part of the field of \ac{KGML}, which combines the data-driven and knowledge-driven worlds to overcome physical inconsistencies, improve generalizability and enhance explainability~\citep{karpatne2022knowledge}.
  Methods encompass famous methods such as \acp{PINN}~\citep{raissi2019}, that punish deviations from physical laws encoded as ODEs or PDEs through an additional regularizing loss term. Furthermore, consistency can be improved by training \ac{ML} models on a combination of simulations from physical models and sparse observations~\citep{CampsValls18sciasi}.
  The approach we introduced as \ac{HM} is used for parameters in the physical part and it is known in the statistics community as semi-parametric regression.
  In this context, very concrete sets of problems were analyzed, such as semi-linear regression problems~\citep{Robinson1988}, proportional hazard models~\citep{Kalbfleisch2023} or varying coefficient models~\citep{Hastie1993}.

\section{Appendix C: Details on Dataset Generation}
  \label{sec:Equations and hybrid modeling problems}
  We compiled a benchmark inspired by symbolic regression problem sets with two-dimensional inputs that can be decomposed into additive or multiplicative components. The equations are derived from established symbolic regression benchmarks \citep{Jin2020,Pagie1997,Vladislavleva2009}, complemented by six additional composite equations. A complete list is provided in Table \ref{tbl:equations}.
  
  To enable inference, we treat selected coefficients or additive terms as physical parameters to be estimated. Training data are sampled from the original domains, with additional extrapolation domains extending beyond the training range. To induce partial dependence between inputs, we set $x_1 = 0.5\,x_0 + x^{\text{uncorr}}_1$, where both $x_0$ and $x^{\text{uncorr}}_1$ are sampled uniformly from the training domain. Samples outside the domain are discarded until the desired dataset size is reached.
  
  To assess robustness and data efficiency, we generate $9$ datasets $\mathcal{D}_{s,\epsilon}$ per equation, varying dataset size $s \in \{128,512,2048\}$ and noise level $\epsilon \in \{0.0001,0.001, 0.01\}$. Gaussian noise with standard deviation $\sigma = \epsilon \cdot Y_{\mathrm{RMS}}$ is added to the targets, where $Y_{\mathrm{RMS}}$ denotes the root-mean-square target value of the training set.
\section{Appendix D: Stability of Rashomon Sets under Hypothesis Restrictions}
  
  We first recall and fix the notation used below.
\paragraph{Notation.}
  \begin{itemize}[nosep]
  \item $\Theta_p$ denotes the compact parameter domain of the physical model $\theta_p$ (we assume $\Theta_p$ is a compact metric space).
  \item $\mathcal F$ denotes the class of auxiliary functions $f_a$, equipped with a topology that makes evaluation in the loss continuous (e.g., the $L^2$ or sup norm topology on a compact input domain, or a finite-dimensional parametrization topology).
  \item For each regularization parameter $\lambda\ge0$ we write $\mathcal F_\lambda\subseteq\mathcal F$ for the admissible auxiliary hypothesis class induced by $\lambda$ (for example an RKHS ball $\{f:\|f\|_{\mathcal H}\le c(\lambda)\}$). We assume $\mathcal F_\lambda$ is nonempty for each $\lambda$.
  \item The hybrid model combines physical and auxiliary components through a continuous composition operator $g:\mathbb R \times \mathbb R \to \mathbb R.$
  \item The unregularized loss on the data is $$\mathcal L(\theta_p,f_a)=\mathbb{E}\!\big[(Y - g(f_p(X_p;\theta_p),f_a(X_a)))^2\big],$$ which we view as a function $\mathcal L:\Theta_p\times\mathcal F\to\mathbb R$.
  \item For a given admissible class $\mathcal F_\lambda$ we define the profiled value function
  $$\Phi(\theta_p,\lambda)=\inf_{f_a\in\mathcal F_\lambda}\mathcal L(\theta_p,f_a).$$
  \item The (constrained) Rashomon set at tolerance $\epsilon\ge 0$ is
  $$\mathcal R_\epsilon(\lambda):=\Big\{\theta_p\in\Theta_p:\;\Phi(\theta_p,\lambda)\le\min_{\theta'\in\Theta_p}\Phi(\theta',\lambda)+ \epsilon\Big\}.$$
  \item The Rashomon diameter is
  $$ D_{\epsilon}(\lambda):=\operatorname{diam}\big(\mathcal R_\epsilon(\lambda)\big)=\sup_{\theta,\theta'\in\mathcal R_\epsilon(\lambda)} \|\theta-\theta'\|.$$
  \end{itemize}
  
  \paragraph{Assumptions.} We collect the regularity conditions used in the theorem.
  \begin{enumerate}[label=(A\arabic*),nosep]
  \item\label{asm:Theta_compact} \(\Theta_p\) is compact (metric space).
  \item\label{asm:L_cont} The loss \(\mathcal L(\theta_p,f_a)\) is jointly continuous in
    \((\theta_p,f_a)\) on \(\Theta_p\times\mathcal F\).
  \item\label{asm:F_compact_val} For each \(\lambda\) the admissible class
    \(\mathcal F_\lambda\) is nonempty and compact (in the chosen topology on
    \(\mathcal F\)).
  \item\label{asm:F_cont} The correspondence \(\lambda\mapsto\mathcal F_\lambda\) is continuous and compact-valued.
  \end{enumerate}
  
  Assumptions \ref{asm:L_cont}--\ref{asm:F_cont} hold in typical
  settings (e.g.\ RKHS balls parameterized by radius or finite-dimensional
  neural-network parameter sets restricted by a norm bound with the parameter
  topology) and they are the standard hypotheses for Berge's maximum theorem.
  We now state the main result.
  
  \setcounter{theorem}{0}
  \begin{theorem}[Upper semicontinuity of the Rashomon diameter]
  \label{thm:usc_diameter}
  Let assumptions \ref{asm:Theta_compact}--\ref{asm:F_cont} hold. Fix a tolerance $\epsilon\ge0$. Then the map $\lambda\mapsto D(\lambda)$ is upper semicontinuous on the domain of $\lambda$.
  In particular, for any $\lambda_0$ and any sequence $\lambda_n\to\lambda_0$,
  $$\limsup_{n\to\infty} D_\epsilon(\lambda_n) \le D_\epsilon(\lambda_0).$$
  \end{theorem}
  
  \begin{proof}
  The proof proceeds in three short steps.
  
  \textbf{Step 1 — Continuity of the profiled value function.}
  Berge's maximum theorem (see e.g., \cite{aliprantis1994infinite} or other standard texts on parametric optimization) provides conditions under which the optimum value and the optimizers of a constrained optimization problem are continuous with respect to the parameters.
  We will restate the theorem, closely following its formulation but adapting it to our context.
  
  We consider $\mathcal F$ and $\Theta_p\times \Lambda$ as topological spaces, where $\Lambda =[0,\infty)$ is the set of possible regularization values. By assumption \ref{asm:L_cont} $\mathcal L:\Theta_p \times \mathcal F \rightarrow \mathbb R$ is continuous. By \ref{asm:F_compact_val}, the correspondence $\Gamma:\ \Lambda \rightrightarrows \mathcal F$ that maps each $\lambda$ to its admissible class $\mathcal F_\lambda$ is compact-valued and nonempty.
  We define the marginal function
  $$\Phi(\theta_p,\lambda)=\inf \{\mathcal L(\theta_p,f_a):f_a\in \Gamma(\lambda)\}$$
  and the set of minimizers
  \begin{align*}
  \Gamma^*(\lambda)&=\arg \min\{\mathcal L(\theta_p,f_a):f_a\in \Gamma(\lambda)\}\\
  &=\{f_a\in\Gamma(\lambda):L(\theta_p,f_a)= \Phi(\theta_p,\lambda)\}.
  \end{align*}
  Note that originally, Berge's maximum theorem is stated with a maximum. But is similarly valid for the minimum (e.g., by simply flipping the sign of the loss).
  Then, since by \ref{asm:F_cont} $\Gamma$ is continuous, we finally obtain that the function $\Phi$ is continuous and the set of maximizers $\Gamma^*$ is upper-hemicontinuous with nonempty and compact values. As a consequence, the $\inf$ may be replaced by $\min$. 
  
  \textbf{Step 2 — Continuity of the minimum profiled value.}
  Let us denote the minimal profiled value by
  $$m(\lambda):=\min_{\theta\in\Theta_p}\Phi(\theta,\lambda).$$
  By continuity of \(\Phi(\cdot,\lambda)\) and compactness of \(\Theta_p\) the
  minimum $m(\lambda)$ is attained and $\lambda\mapsto m(\lambda)$ is
  continuous.
  
  \textbf{Step 3 — upper semicontinuity of the diameter.}
  Finally, we prove the main statement. We fix $\lambda_0\in \Lambda$ and choose a sequence $\lambda_n\to\lambda_0$. For each $n$, we choose
  $\theta_n,\theta_n'\in\mathcal R_\epsilon(\lambda_n)$ such that
  $$\|\theta_n-\theta_n'\|\ge D(\lambda_n) - \frac{1}{n}.$$
  Those are sequences of almost maximizers for distance within $\mathcal R_\epsilon(\lambda_n)$. Because $\Theta_p$ is compact, the sequences $(\theta_n)_{n\in \mathbb N}$ and $(\theta_n')_{n\in \mathbb N}$ have convergent subsequences. In order to simplify the notation, we assume the whole sequences converge:
  $$\theta_n \to \bar\theta,\qquad \theta_n' \to \bar\theta'.$$
  
  We must show $\bar\theta,\bar\theta'\in\mathcal R_\epsilon(\lambda_0)$. By
  definition of admissibility, i.e., $\theta_n,\theta_n'\in\mathcal R_\epsilon(\lambda_n)$, for every $n$ there exists $f_n\in\mathcal F_{\lambda_n}$ with
  $$\mathcal L(\theta_n,f_n) \le m(\lambda_n) + \epsilon,$$
  where the same holds true for $\theta_n'$.
  Since each $\mathcal F_{\lambda_n}$ is compact and the family is continuous in $\lambda$, the sequence $(f_n)_{n\in \mathbb N}$ has accumulation points in $\mathcal F_{\lambda_0}$. Let $f_{*}$ be any such accumulation point (pass to a subsequence if necessary so that $f_n\to f_*$). By joint continuity of $\mathcal L$ and continuity of $m(\lambda)$ we may pass to the limit:
  \begin{align*}
 \mathcal L(\bar\theta,f_*) &= \lim_{n\to\infty}\mathcal L(\theta_n,f_n)\\
 &\le \lim_{n\to\infty}\big(m(\lambda_n)+\epsilon\big)=m(\lambda_0)+\epsilon.
  \end{align*}
  Hence $\bar\theta\in\mathcal R_\epsilon(\lambda_0)$. The same argument applies to $\bar\theta'$, so $\bar\theta',\bar\theta\in\mathcal R_\epsilon(\lambda_0)$.
  
  Finally, we note that
  $$D(\lambda_n)\le \|\theta_n-\theta_n'\|+ \frac{1}{n}.$$
  yields
  $$\limsup_{n\to\infty} D(\lambda_n)\le\limsup_{n\to\infty} \|\theta_n-\theta_n'\|,$$
  when applying lim sup to both sides.
  Therefore
  \begin{align*}
  \limsup_{n\to\infty} D(\lambda_n)&\le\limsup_{n\to\infty} \|\theta_n-\theta_n'\|=\|\bar\theta-\bar\theta'\|\\
  &\le\sup_{\theta,\theta'\in\mathcal R_\epsilon(\lambda_0)}\|\theta-\theta'\|=D(\lambda_0),
  \end{align*}
  which proves upper semicontinuity.
  \end{proof}

  \paragraph{Remarks.}
  \begin{enumerate}[nosep]
  \item Operational satisfaction of A1--A4: The assumptions of compactness and continuity are interpreted at the level of realized auxiliary functions rather than neural network parameters. In our implementation, admissibility is enforced through a penalty on the output variability of the auxiliary neural network,
  $$
  \Omega(f_a) = \mathrm{Var}_{x \sim \mathcal D_{\text{train}}}[f_a(x)].
  $$
  Although neural network parameter spaces are not compact, the variance penalty encourages uniform boundedness of admissible functions on the finite training domain and prevents arbitrarily oscillatory solutions in practice. Combined with continuity of the network mapping and of the loss, this yields an operational setting in which the Rashomon sets vary stably under hypothesis-class restriction, matching the conditions required for Theorem~\ref{thm:usc_diameter}. The result should therefore be interpreted as describing the limiting behavior of the controlled function classes approximated by the continuation procedure.
  \item The result applies to both additive and multiplicative hybrid models and more generally to any continuous composition operator $g$.
  \item We obtain only upper semicontinuity in general: $D(\lambda)$ can decrease discontinuously when $\lambda$ changes (a component of the  Rashomon set can disappear), but it cannot jump up in the limit. This justifies the continuation/search procedure used in the algorithm.
  \item Stronger hypotheses (e.g., uniqueness of minimizers and local strict convexity in $\theta_p$) yield continuity (and under further structure monotonicity) of $D(\lambda)$.
  \end{enumerate}
  
  \begin{figure}[t]
      \centering
      \includegraphics[width=\columnwidth]{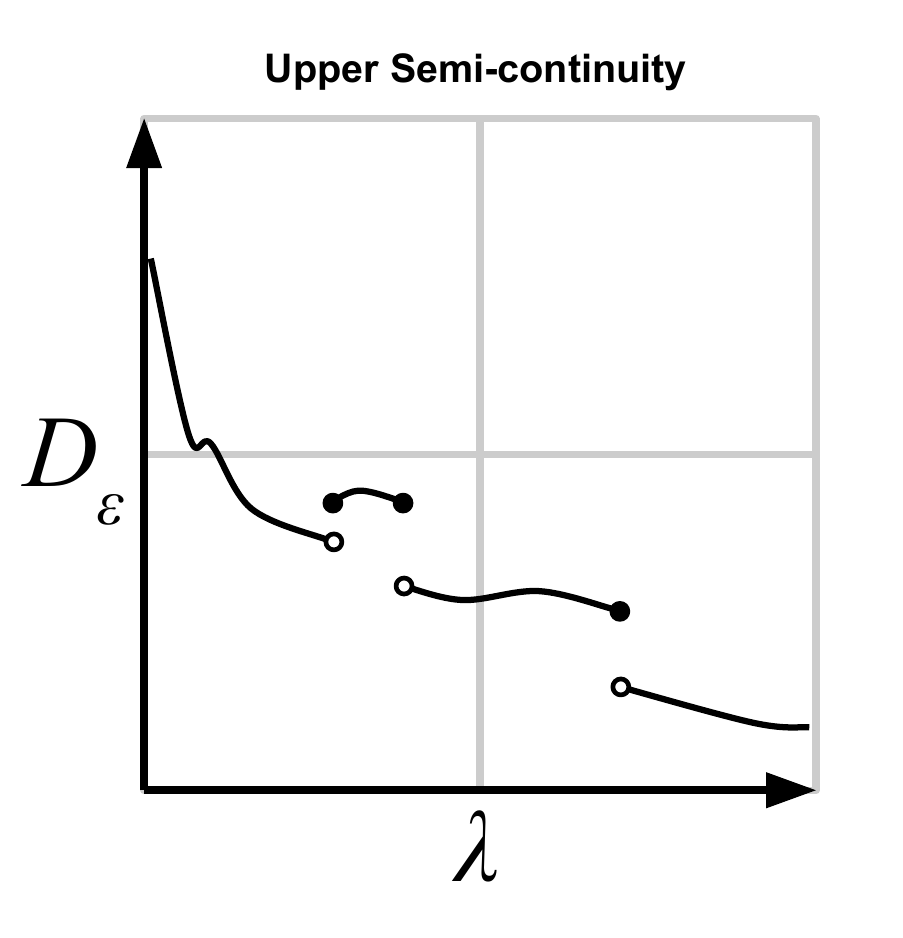}
      \caption{Schematic illustration of upper semi-continuity. Under this property, when decreasing the regularization strength, the Rashomon diameter may jump downward, but it cannot jump upward. As long as the steps are sufficiently small, we should not encounter a sudden loss of admissibility.}
      \label{fig: usc}
  \end{figure}
  
  \section{Appendix E: Implementation Details}
  \label{sec:implementation_details}
  \subsection{Choice of Parameters}
  \paragraph{Performance tolerance $\epsilon$.}
  The Rashomon tolerance $\epsilon$ defines which models are considered near-optimal in terms of predictive performance. It should reflect the irreducible uncertainty of the learning problem rather than optimization noise.
  
  Our primary estimate of $\epsilon$ is based on the empirical noise floor. We train an ensemble of purely non-parametric models and evaluate their validation losses. Let $\sigma_{\mathcal L}$ be the standard deviation of the outlier-adjusted validation losses across the ensemble. We set
  $$\epsilon = \sigma_{\mathcal L},$$
  corresponding to the one-standard-error rule commonly used in model selection. This choice avoids excluding statistically indistinguishable models while preventing excessive enlargement of the Rashomon set.
  
  \emph{Fallback.}
  If the unconstrained hybrid-model ensemble ($\lambda=0$) exhibits pathological behavior (e.g., only a single model is in the Rashomon set), we instead estimate $\epsilon$ from the unregularized hybrid ensemble by taking the performance spread among the top-performing fraction of models. In particular, we set $\epsilon$ to the difference between the best loss and the worst loss among the top $20\%$ of models. This provides a conservative yet robust estimate of near-optimal variability.
  
  \paragraph{Target resolution $\delta$.}
  The target resolution $\delta$ specifies the maximum acceptable uncertainty in the physical parameter $\theta_p$ induced by equifinality. Unlike $\epsilon$, which reflects predictive indistinguishability, $\delta$ encodes an application-level notion of identifiability.
  
  Our default choice of $\delta$ is derived from the intrinsic resolution of the physical model. Let $\theta_p^{\mathrm{phys}}$ denote the optimum of the pure physical model and let $H_{\mathrm{phys}}$ be the Hessian of the physical loss $\mathcal L(\theta_p,0)$ evaluated at this point. Under a local quadratic approximation, deviations $\Delta\theta_p$ satisfying
  $$ \mathcal L(\theta_p^{\mathrm{phys}}+\Delta\theta_p,0) \le \mathcal L(\theta_p^{\mathrm{phys}},0)+\epsilon
  $$
  obey
  $$|\Delta\theta_p| \lesssim \delta_{\mathrm{phys}} =\sqrt{\frac{2\epsilon}{H_{\mathrm{phys}}}}.$$
  
  Since this estimate relies on local curvature and ignores compensation by the auxiliary component, we soften it by a constant factor and set
  $$
  \delta = \sqrt{3}\,\delta_{\mathrm{phys}}.
  $$
  This choice balances robustness and bias and was found to be stable across problem settings.
  
  \emph{Fallback.}
  In problems where the profiled physical loss is locally well-conditioned, $\delta$ can be derived from curvature-based sensitivity analysis. However, when the loss exhibits flat or indefinite directions, which indicates practical non-identifiability, data-driven resolution estimates become unstable and highly sensitive to optimization artifacts. In these cases, we adopt a scale-aware fixed resolution,
  $$\delta = \alpha \, (\theta_{\max}-\theta_{\min}),$$
  with $\alpha = 0.025$ in all experiments. For the parameter domain
  $\theta_p\in[-10,10]$, this corresponds to $\delta=0.5$.
  
  This choice ensures that the continuation procedure enforces a consistent and interpretable notion of identifiability across problems, without relying on unreliable local curvature information.
  
  \paragraph{Regularization schedule.}
  We use an exponential schedule in the coarse search phase (multiplicative factor $\gamma$) to efficiently span orders of magnitude in regularization strength, consistent with standard practice in regularized regression. Refinement proceeds via multiplicative reductions ($\eta=1-2^{-k}$) with increasing $k$ to approximate the minimal admissible regularization without assuming continuity or monotonicity.
  
  \paragraph{Ensemble size.}
  The ensemble size $M$ controls the empirical approximation of the Rashomon set. For our experiments, we set $M=100$. Larger $M$ improves coverage of near-optimal solutions but increases computational cost. In practice, moderate ensemble sizes suffice to reliably detect equifinality.
  
  \paragraph{Stopping criterion.}
  Refinement terminates at a final violation of admissibility after the refinement step size has reached a minimum level of $\eta=1-2^{-k_{max}}$. The returned $\lambda$ approximates the infimum of admissible regularization strengths from above.
  
  \subsection{Regularization}
  Regularization is applied exclusively to the auxiliary component $f_a$ and serves to restrict the admissible hypothesis class. We do not include the regularization term in the Rashomon loss; instead, for each regularization strength $\lambda$, we evaluate equifinality using the unregularized loss.
  
  For each hybrid model and dataset, we apply the continuation-based algorithm
  described in algorithm \ref{alg:continuation}. We initialize the search at
  $\lambda=0$ and increase regularization exponentially ($\lambda \in
  \{10,10^2,10^3,10^4,10^5, 10^6\}$) until an admissible Rashomon set is found. We then
  refine the solution by multiplicative reductions with factor $1-2^{-k}$ with increasing $k$ up to $k_{\text{max}}=4$.
  
  \paragraph{Form of auxiliary regularization.}
  The regularization is imposed on the variability of the auxiliary component $f_a$ rather than on its weights. In this way, we effectively discourage flexible functions while allowing a constant bias or factor to be learned without penalty. Concretely, for each candidate model, we penalize deviations of $f_a$ from its mean output over the training inputs. We define the regularization functional
  $$\Omega(f_a)=\mathbb{E}_{X_a}\big[(f_a(X_a) - \mathbb{E}_{X_a}\big[f_a(X_a)\big])^2\big],$$
  which measures the variance of the auxiliary contribution.
  
\paragraph{Hybrid neural networks}
  Hybrid models are trained by jointly optimizing the physical parameter $\theta_p$ and the weights of the neural network $f_a$ using gradient-based methods. Unlike standard neural networks, hybrid models involve a small number of interpretable parameters coupled to a high-dimensional auxiliary component, making optimization and inference particularly sensitive to equifinality.
  We use the Adam optimizer with a learning-rate scheduler and incorporate a line search for physical parameter updates to improve robustness across problems with varying parameter sensitivities. Batch sizes are chosen proportional to dataset size. The neural network architecture consists of a two-layer ReLU network with 64 hidden units and batch normalization. For problems involving division, a final softplus activation ensures numerical stability.

\section{Appendix F: Additional Results}
  \label{sec:additional_results}
  
  \subsection{Illustrative Example}
\begin{figure*}[t]
      \centering
      \includegraphics[width=\linewidth]{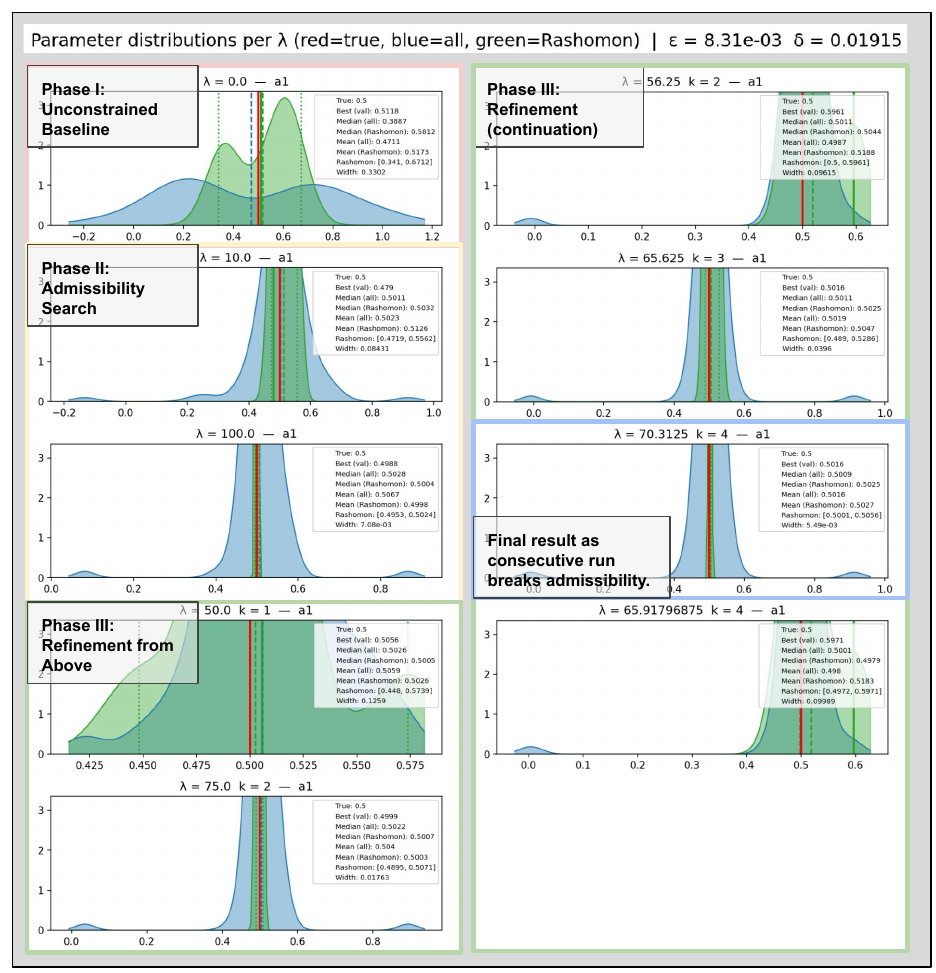}
      \caption{Evolution of physical parameter distributions during the three phases of Algorithm 1. The green region denotes the induced Rashomon set, blue indicates the full ensemble distribution and the red line represents the ground truth. In this problem (Jin-3-3), we attempt to infer $a_1$ in $a_1 \cdot  x_1 ^ 3 -1.2 \cdot  x_1 + f_a(x_0,x_1)$ with 2048 data points and noise level $0.0001$}
      \label{fig: Illustrative Example}
  \end{figure*}

  In Fig. \ref{fig: Illustrative Example}, we can follow the practical progression of the continuation algorithm through three distinct phases, typically culminating in a Case 3 termination (Refinement). The procedure begins with an unconstrained baseline ($\lambda=0.0$), characterized by high equifinality, with the Rashomon set width spanning $0.3302$. By executing a coarse search and subsequent multi-resolution refinement, the algorithm identifies a minimal regularization level ($\lambda=70.3125$) that contracts the parameter uncertainty to a width of $9.70e-03$ while successfully recovering a value very close to the ground-truth physical parameter, $\theta=0.5016$.
  
  \label{sec: illustrative example}

  \subsection{Algorithm Termination Analysis}\label{sec:termination_ana}
The continuation-based algorithm for Rashomon-set control (Algorithm 1) categorizes the inference results into three primary termination regimes based on the feasibility of the target resolution $\delta$. Table \ref{tab:term_counts} summarizes the aggregate frequency of these cases across all operators and experimental configurations.

  \begin{table}[t]
  \centering
  \caption{Termination Case Distribution (Case 1 / Case 2 / Case 3)}
  \label{tab:term_dist}
  \begin{tabular}{lccc}
  \hline
  \textbf{Sample Size} & \textbf{Noise: 0.0001} & \textbf{Noise: 0.001} & \textbf{Noise: 0.01} \\ \hline
  \textbf{128.0} & 6 / 38 / 10 & 7 / 36 / 11 & 8 / 35 / 11 \\
  \textbf{512.0} & 9 / 17 / 28 & 10 / 17 / 27 & 6 / 15 / 33 \\
  \textbf{2048.0} & 12 / 11 / 31 & 10 / 14 / 30 & 10 / 11 / 33 \\ \hline
  \end{tabular}
  \end{table}
  
  \begin{table*}[t]
  \centering
  \caption{Aggregate Termination Case Counts Across All Problems}
  \label{tab:term_counts}
  \begin{tabular}{lp{8cm}r}
  \hline
  \textbf{Termination Case} & \textbf{Description} & \textbf{Total Count} \\ \hline
  \textbf{Case 1: $\lambda_0$ OK} & Implicit regularization is sufficient to achieve the target resolution $\delta$ during the baseline phase. & 78 \\
  \textbf{Case 2: Smallest Diam.} & No admissible regularization exists up to $\lambda_{max}$; the algorithm returns the most identifiable solution achieved. & 194 \\
  \textbf{Case 3: Refinement} & An admissible $\lambda$ is identified and refined via multi-resolution continuation to approximate the infimum $\lambda^*$. & 214 \\ \hline
  \textbf{Total} & & \textbf{486} \\ \hline
  \end{tabular}
  \end{table*}
  
  The distribution of these outcomes varies significantly with experimental conditions. Table \ref{tab:term_dist} details the termination cases categorized by sample size $s$ and noise level $\sigma$. One can see that at lower sample sizes, the model tends to avoid finding an admissible regularization, whereas with more data, the algorithm enters the refinement phase, yielding an admissible Rashomon set.

  \paragraph{Empirical Trends in Termination}
  An analysis of the termination distribution yields several key insights:
  \begin{itemize}
      \item The continuation procedure follows a structured three-stage approach: baseline testing, coarse exponential search and step-size refinement.
      \item Case 1 outcomes confirm that physical model structures occasionally provide sufficient inherent resolution without additional penalty terms.
      \item The prevalence of Case 2 in small-sample regimes indicates that a target resolution $\delta$ may be fundamentally incompatible with limited data.
      \item As sample size increases from 128 to 2048, a distinct shift from Case 2 to Case 3 is observed, demonstrating that higher data availability facilitates successful identification of an admissible regularization boundary.
      \item The multi-resolution refinement stage (Case 3) allows for an arbitrarily fine approximation of the boundary $\lambda^*$, maximizing auxiliary flexibility while controlling practical parameter resolution.
      \item Consistency across noise levels suggests that the data-driven estimation of the Rashomon tolerance $\epsilon$ effectively scales with the irreducible noise floor
  \end{itemize}
  
  \subsection{Stratified Results}
\begin{figure}[t]
      \centering
      \includegraphics[width=\columnwidth]{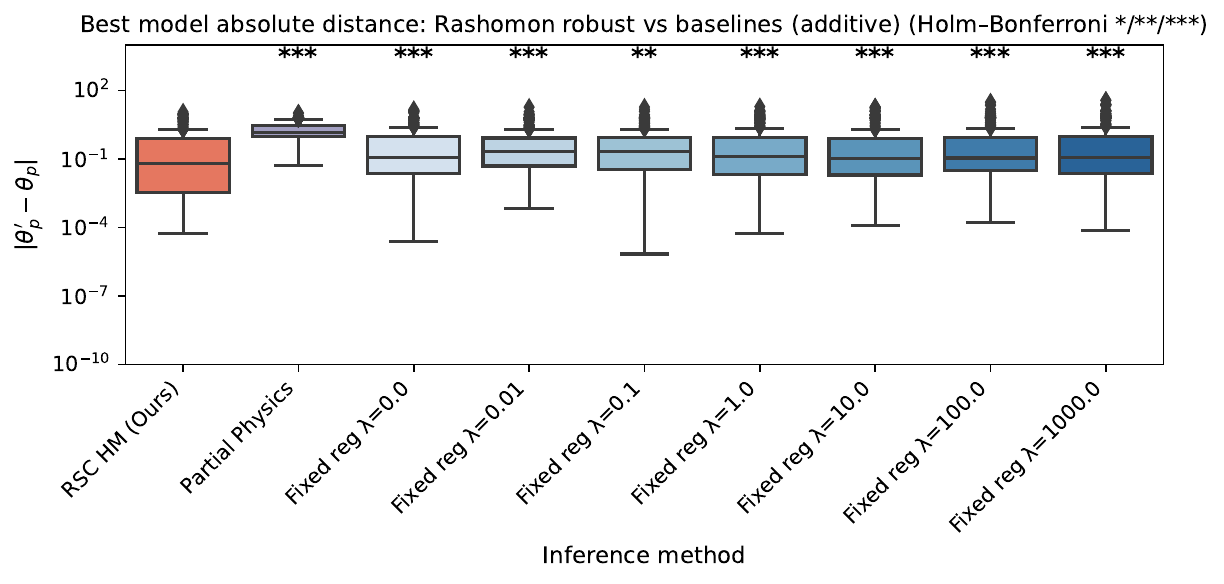}
      \caption{Boxplots show the absolute error of the physical parameters for the model selected by training-set performance on the problems with additive operator. The proposed Rashomon-set–controlled approach achieves significantly lower error compared to baselines (Holm–Bonferroni corrected pairwise tests; *** p < 0.001).}
      \label{fig: inference boxplot additive}
  \end{figure}

\begin{figure}[t]
      \centering
      \includegraphics[width=\columnwidth]{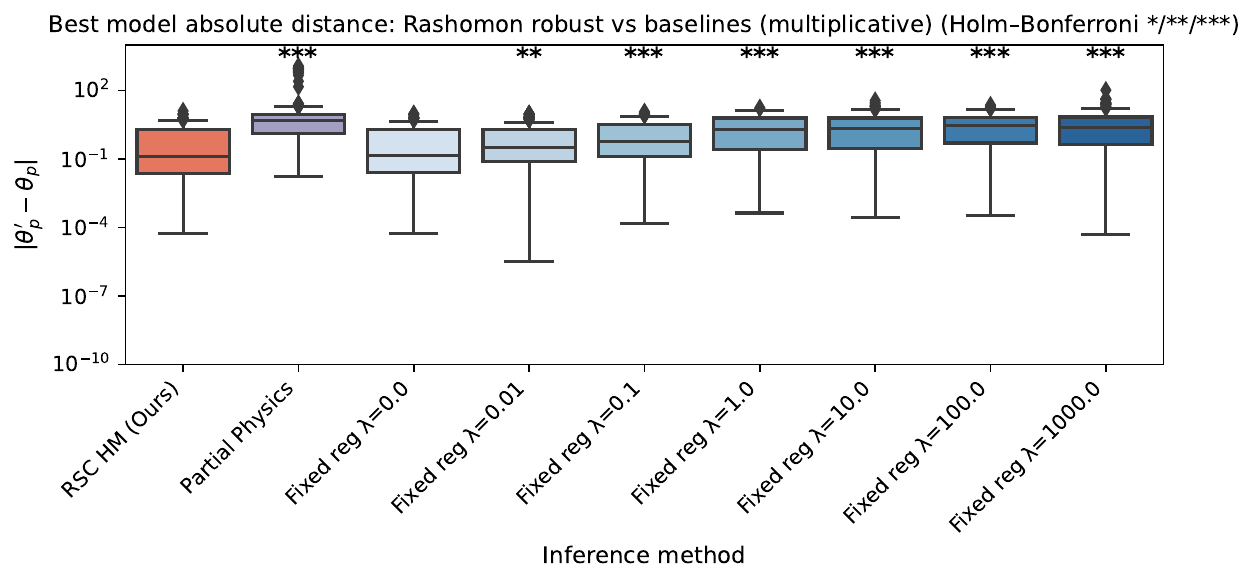}
      \caption{Boxplots show the absolute error of the physical parameters for the model selected by training-set performance on the problems with multiplicative operator. The proposed Rashomon-set–controlled approach achieves significantly lower error compared to baselines except for the runs without any regularization (Holm–Bonferroni corrected pairwise tests; *** p < 0.001).}
      \label{fig: inference boxplot multiplicative}
  \end{figure}

\begin{figure}[t]
      \centering
      \includegraphics[width=\columnwidth]{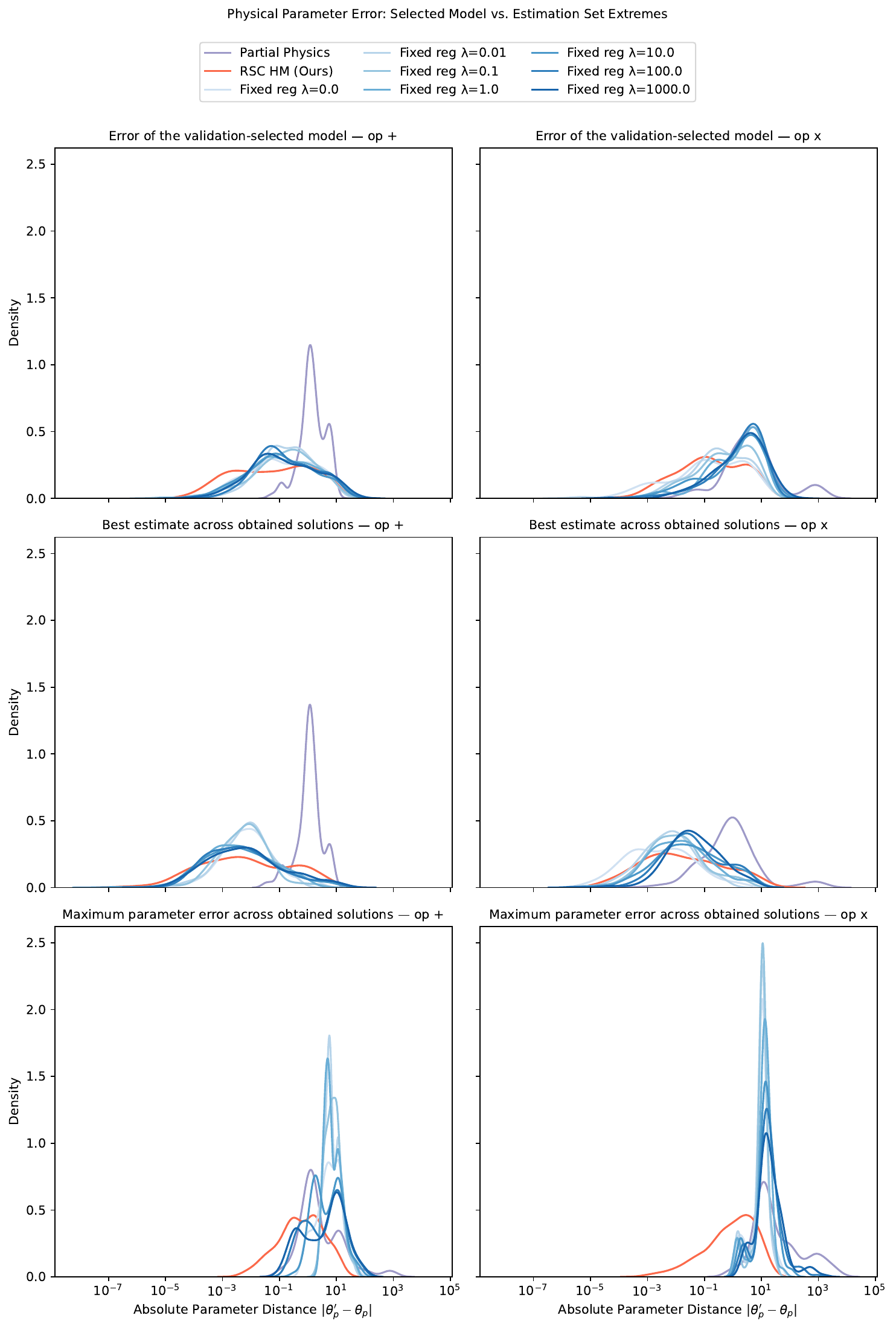}
      \caption{Parameter inference accuracy and stability across methods. For each inference method, we report the physical-parameter error of (i) the selected model (chosen by training performance), (ii) the best estimate and (iii) the worst estimate among all solutions obtained by the training procedure separated by operator. Rashomon-set–controlled regularization preserves achievable accuracy while substantially reducing worst-case error, indicating more stable and less ambiguous parameter inference. This finding is robust over problems of both types.}
      \label{fig: inference grid}
  \end{figure}

\begin{figure}[t]
      \centering
      \includegraphics[width=\columnwidth]{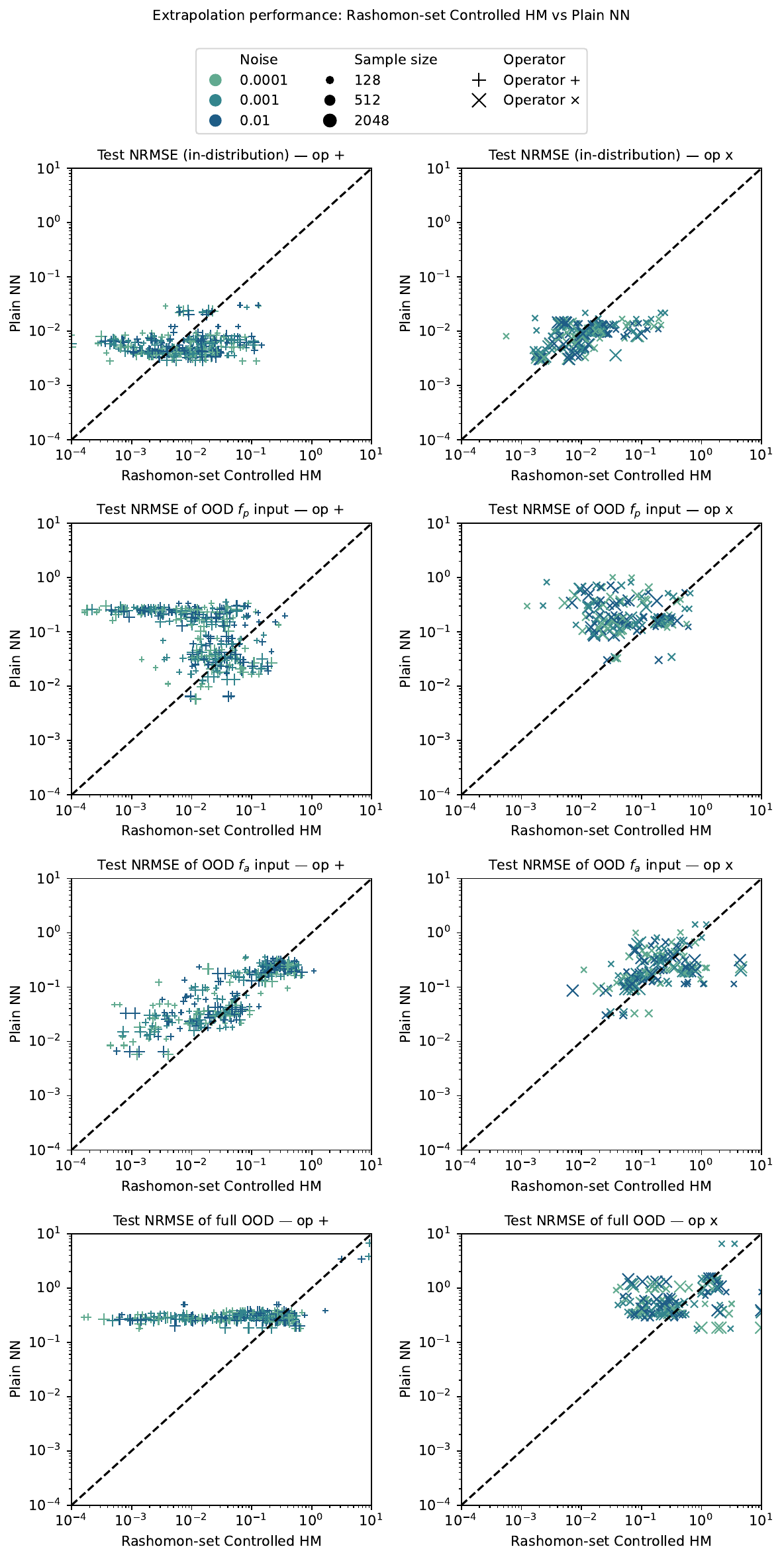}
      \caption{Model performance over different test scenarios comparing a plain NN and the Rashomon-set Controlled HM separated by operator type. For all problems, we selected models based on training-set performance. While the plain NN has a slight edge in distribution, in the extrapolation tasks, the hybrid modeling approach clearly shows an overall advantage.}
      \label{fig: extrapolation}
  \end{figure}

\begin{figure}[t]
      \centering
      \includegraphics[width=\columnwidth]{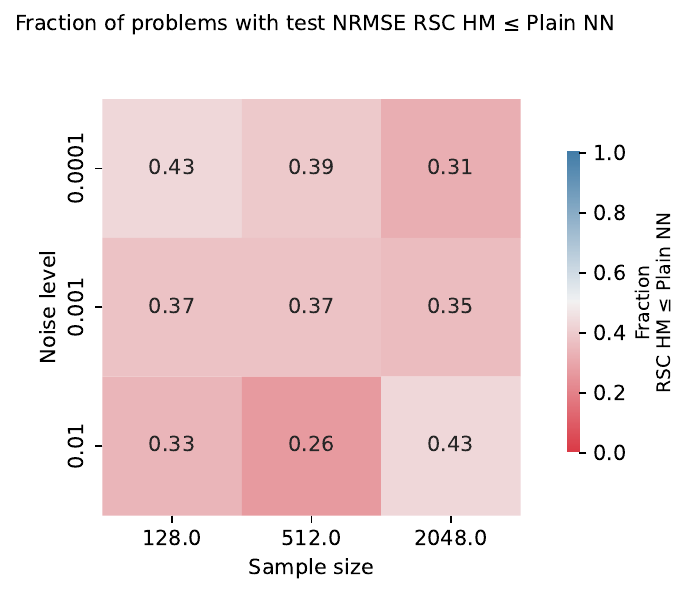}
      \caption{Model performance in-distribution of plain NN against RSC HM. Each field shows the fraction of problems in which the RSC HM yielded a lower NRMSE on the test set. Overall the plain NN is performing better than the RSC HM for all scales and sample sizes. This is unsurprising as the neural networks in both approaches are the same but the physical component adds more complexity to the optimization of the HM. It shows that, in-distribution, a plain neural network might be a safer choice and HM should be used for inference or extrapolation.}
      \label{fig: heatmap performance}
  \end{figure}

  We provide a few additional results stratifying by operator in Fig. \ref{fig: inference boxplot additive}, Fig. \ref{fig: inference boxplot multiplicative}, Fig. \ref{fig: inference grid}, Fig. \ref{fig: extrapolation}. Additionally, Fig. \ref{fig: heatmap performance} shows the performance of the hybrid model against the neural network in-distribution over varying sample sizes and noise levels.
  
\section{Appendix G: Ablation Studies}
\subsection{Locally insensitive to the target resolution $\delta$}
\label{sec:delta_sensitivity}
\begin{figure}[t]
    \centering
    \includegraphics[width=\columnwidth]{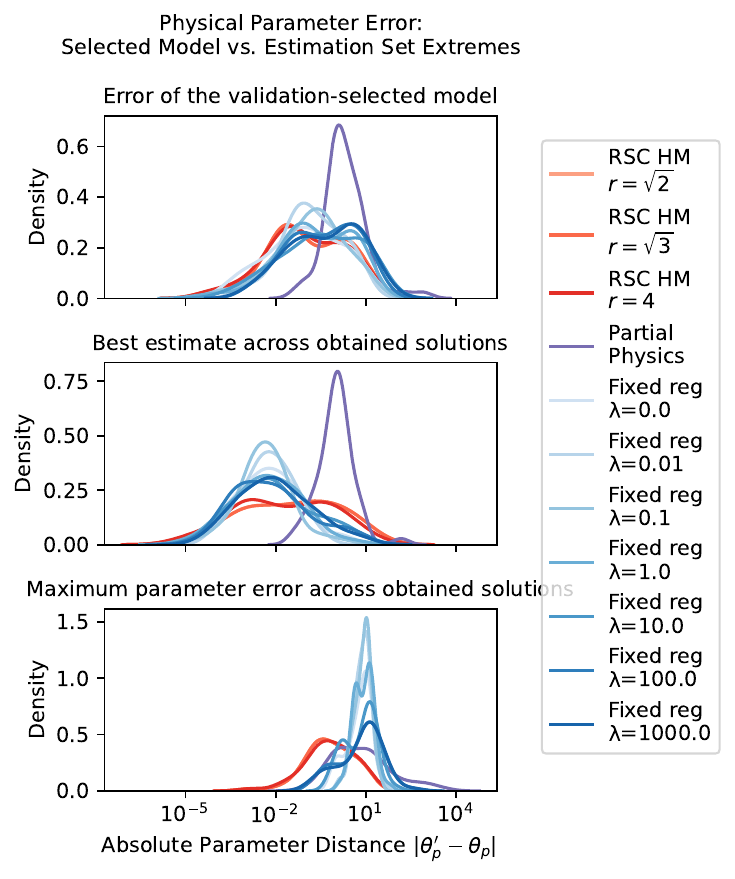}
    \caption{Parameter errors of RSC across regime of target resolutions $\delta$. The per-problem target resolution $\delta = r \cdot C^{\mathrm{phys}}_{\epsilon}$ is varied in the range of $r$ spanning from $\sqrt{2}$ to $4$ for one fixed sample size ($n=512$) and noise level ($\epsilon=0.001$). The parameter-error distributions are not changed substantially in the chosen range highlighting that the choice of $\delta$ is not driving our conclusions.}
    \label{fig: delta sensitivity}
\end{figure}

The target resolution $\delta$ is a task-level quantity, specifying how precisely the physical parameter must be resolved for the downstream scientific question, and on the real-world problems we set it directly from domain knowledge (for instance, based on the reported uncertainty on $Q_{10}$). The synthetic benchmark, by contrast, has no associated downstream task, so no such $\delta$ is available. We therefore
synthesize a per-problem resolution $\delta = r \cdot C^{\mathrm{phys}}_{\epsilon}$ from the intrinsic resolution scale of the physical model, with $r$ a fixed factor. We want to confirm that this choice of factor does not drive our conclusions. For this reason, we repeat the benchmark analysis for one fixed sample size ($n=512$) and noise level ($\epsilon=0.001$) for $r$ spanning from $\sqrt{2}$ to $4$.
Figure~\ref{fig: delta sensitivity} shows that the parameter-error distributions are nearly invariant across this chosen range of factors $r$, and that the reduction in worst-case error relative to the fixed-regularization baselines is preserved throughout. The benchmark results are therefore not an artifact of the resolution heuristic.
We note however, that on any specific problem, $\delta$ should be set to a resolution that is meaningful for that problem.

\subsection{Sensitivity to the ensemble size}
\label{sec:ensemble_size_sensitivity}

\begin{figure}[t]
    \centering
    \includegraphics[width=\columnwidth]{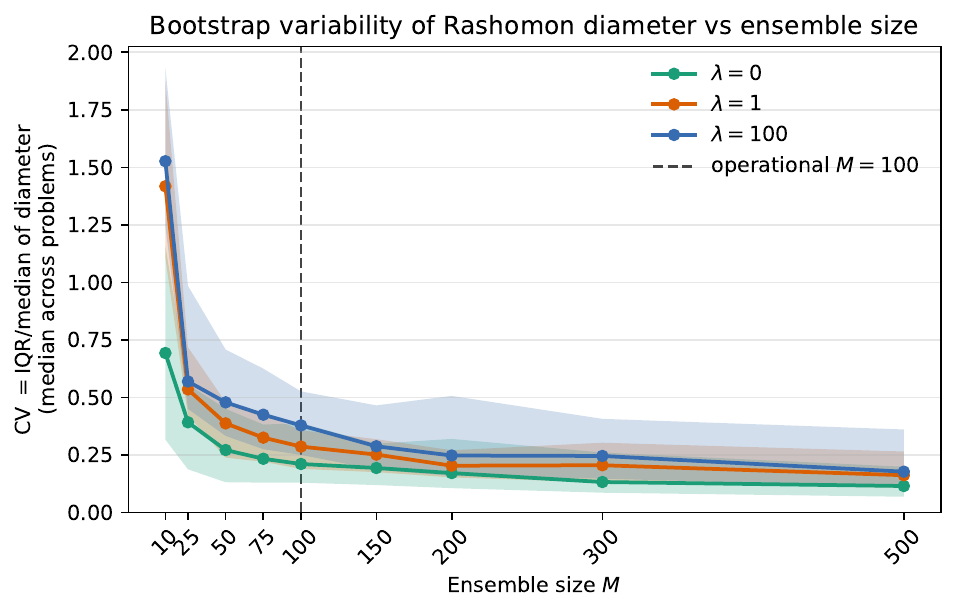}
    \caption{Stability of estimated diameters with increasing ensemble size. We plot the spread of the robust coefficient of variation of the estimated diameters over the set of 54 problems for medium noise level and dataset size. The robust coefficient of variation is computed over $100$ bootstrapped ensembles of size $M$ from a pool of $1000$ runs as the interquartile range of the estimated diameters divided by the median of the estimated diameters. The curves fall steeply between $M=10$ and $M=50$, then flatten, stabilizing around $M=100$ with diminishing returns beyond. We therefore consider $M=100$ adequate for our purposes.}
    \label{fig: ensemble size sensitivity}
\end{figure}

Since we approximate the Rashomon set and its diameter with a finite ensemble
of independently trained models, we need to assess if the estimate is robust or just the result of a specific ensemble draw. To do so, we analyze how the variability of a specific estimated diameter changes with the ensemble size $M$.
We fix noise level and dataset size at medium values and vary the regularization level $\lambda$ in the range $\{0, 1, 100\}$.
We run a total of $1000$ independently trained runs for each problem and each regularization level and draw $100$ bootstrap ensembles of size $M$ from the pool of runs. For each one, we compute the Rashomon diameter and then compute over the set of diameters per bootstrapped ensemble the robust coefficient of variation (interquartile range divided by median). Figure~\ref{fig: ensemble size sensitivity} reports the median and interquartile range of this quantity across the $54$ problems for each regularization level.

The relative dispersion falls steeply between $M=10$ and $M=50$ and then flattens, reaching roughly $0.20$ at $M=100$ with only marginal reductions beyond. We therefore regard the estimate as stabilized, albeit not fully converged. Hence, we adopt $M=100$ for our purposes and use it in all experiments. The ordering across regularization levels is consistent with the geometry of the underlying sets: the broad near-optimal sets at $\lambda=0$ yield the most stably sampled diameters, whereas the small diameters at $\lambda=100$ exhibit higher \emph{relative} dispersion despite their smaller absolute size.

\section{Appendix H: Reproducibility Details}
\begin{enumerate}
    \item \textbf{Compute infrastructure:} All experiments were run on a compute cluster with nodes of 250GB memory, Linux operating systems and Intel Xeon E5-2660 v4 CPUs. The neural networks were trained in Jax version 0.4.30.
    \item \textbf{Pedagogical references} For readers less familiar with deep learning, we recommend the deep learning book~\cite{Goodfellow-et-al-2016} freely available at http://www.deeplearningbook.org as a great introduction. For an overview of knowledge and machine learning integration techniques, we refer to the book on \emph{Knowledge-guided machine learning}~\cite{karpatne2022knowledge}.
\end{enumerate}

\end{document}